\documentclass[12pt,a4paper]{article}
\usepackage[a4paper,margin=2cm,headheight=14pt]{geometry}

\usepackage[T1]{fontenc}
\usepackage[utf8]{inputenc}
\usepackage{textcomp}
\usepackage{amsmath,amssymb,amsfonts,amsthm}
\usepackage{newtxtext}
\usepackage{newtxmath}
\usepackage[scaled=0.92]{helvet}
\usepackage{bm}
\usepackage{microtype}
\usepackage{setspace}

\usepackage[backend=biber,style=authoryear,maxcitenames=2,mincitenames=1,
            sortcites]{biblatex}
\usepackage{graphicx}
\graphicspath{{figures/}}
\usepackage{subcaption}
\usepackage{float}
\usepackage{afterpage}
\usepackage{placeins}
\usepackage{booktabs}
\usepackage{multirow}
\usepackage{array}
\usepackage{siunitx}
\usepackage{threeparttable}
\usepackage{tabularx}
\usepackage{longtable}
\usepackage{pdflscape}
\usepackage{caption}
\usepackage{changepage}
\usepackage{xcolor}
\definecolor{linkblue}{HTML}{1170ec}

\usepackage{enumitem}
\usepackage{algorithm}
\usepackage{algpseudocode}
\usepackage{xspace}
\usepackage{pifont}

\usepackage{titlesec}
\usepackage{fancyhdr}
\titleformat{\section}{\Large\sffamily\bfseries}{\thesection}{0.75em}{}
\titleformat{\subsection}{\large\sffamily\bfseries}{\thesubsection}{0.75em}{}
\titleformat{\subsubsection}{\normalsize\sffamily\bfseries}{\thesubsubsection}{0.75em}{}
\titleformat{\paragraph}[runin]{\normalsize\sffamily\bfseries}{\theparagraph}{0.75em}{}[.]
\titleformat{\subparagraph}[runin]{\normalsize\sffamily\bfseries}{\thesubparagraph}{0.75em}{}[.]
\titlespacing*{\section}{0pt}{2.0ex plus .5ex minus .2ex}{1.0ex plus .2ex}
\titlespacing*{\subsection}{0pt}{1.6ex plus .4ex minus .2ex}{0.8ex plus .2ex}
\titlespacing*{\subsubsection}{0pt}{1.3ex plus .3ex minus .1ex}{0.6ex plus .1ex}
\titlespacing*{\paragraph}{0pt}{1.0ex plus .2ex minus .1ex}{0.5em}
\titlespacing*{\subparagraph}{0pt}{1.0ex plus .2ex minus .1ex}{0.5em}
\fancypagestyle{plain}{%
  \fancyhf{}
  \fancyfoot[C]{\thepage}
  
  }

\renewenvironment{abstract}{%
  \begin{adjustwidth}{1.5em}{1.5em}
  \small
  \par\noindent\rule{\linewidth}{0.6pt}\par\vspace{4pt}
  \noindent\textsf{\bfseries Abstract.}\hspace{0.5em}\ignorespaces
}{%
  \par\vspace{4pt}\noindent\rule{\linewidth}{0.6pt}\par
  \end{adjustwidth}}

\setlist{nosep,topsep=5pt,itemsep=2pt,parsep=1pt,leftmargin=1.8em}
\setlist[enumerate]{label=(\roman*)}
\renewcommand{\arraystretch}{1.22}
\floatname{algorithm}{Algorithm}
\definecolor{algorithmaccent}{HTML}{334E68}
\newenvironment{breakablealgorithm}
  {\par\addvspace{\intextsep}\noindent}
  {\par\addvspace{\intextsep}}
\algrenewcommand{\algorithmicindent}{1.55em}
\algrenewcommand\algorithmicrequire{\textsf{\bfseries Input}:}
\algrenewcommand\algorithmicensure{\textsf{\bfseries Output}:}
\algrenewcommand\algorithmiccomment[1]{\hfill
  \textcolor{black!62}{\(\triangleright\) \footnotesize\textit{#1}}}
\newcommand{\algphase}[1]{%
  \Statex\addvspace{0.45\baselineskip}%
  \textcolor{algorithmaccent}{\sffamily\bfseries #1}%
  \addvspace{0.12\baselineskip}}

\newcommand{\RNAD}{RNAD\xspace}

\DeclareMathOperator{\sgn}{sgn}
\newtheorem{remark}{Remark}

\usepackage[colorlinks=true,linkcolor=linkblue,citecolor=linkblue,
  urlcolor=linkblue]{hyperref}

\newbibmacro*{cite:labeldate+extradate:nolink}{%
  \iffieldundef{labelyear}
    {}
    {\printlabeldateextra}}
\renewbibmacro*{cite}{%
  \printtext[bibhyperref]{%
    \iffieldundef{shorthand}
      {\ifboolexpr{test {\ifnameundef{labelname}}
                   or test {\iffieldundef{labelyear}}}
         {\usebibmacro{cite:label}%
          \setunit{\printdelim{nonameyeardelim}}}
         {\printnames{labelname}%
          \setunit{\printdelim{nameyeardelim}}}%
       \usebibmacro{cite:labeldate+extradate:nolink}}
      {\printfield{shorthand}}}}
\renewbibmacro*{textcite}{%
  \ifnameundef{labelname}
    {\iffieldundef{shorthand}
       {\printtext[bibhyperref]{%
          \usebibmacro{cite:label}%
          \setunit{%
            \global\booltrue{cbx:parens}%
            \printdelim{nonameyeardelim}\bibopenparen}%
          \ifnumequal{\value{citecount}}{1}
            {\usebibmacro{prenote}}
            {}%
          \usebibmacro{cite:labeldate+extradate:nolink}}}
       {\printtext[bibhyperref]{\printfield{shorthand}}}}
    {\printtext[bibhyperref]{%
       \printnames{labelname}%
       \setunit{%
         \global\booltrue{cbx:parens}%
         \printdelim{nameyeardelim}\bibopenparen}%
       \ifnumequal{\value{citecount}}{1}
         {\usebibmacro{prenote}}
         {}%
       \usebibmacro{citeyear:nolink}}}}
\newbibmacro*{citeyear:nolink}{%
  \iffieldundef{shorthand}
    {\iffieldundef{labelyear}
       {\usebibmacro{cite:label}}
       {\printlabeldateextra}}
    {\printfield{shorthand}}}

\title{RNAD: A Regime-Normalized, Tail-Robust and Direction-Aware Loss for Deep Time-Series Forecasting}

\author{Nabeel Ahmad Saidd\\
Dr. A. P. J. Abdul Kalam Technical University, Lucknow, India\\
\href{mailto:nabeelahmadsaidd@gmail.com}{\texttt{nabeelahmadsaidd@gmail.com}}}
\date{}

\begin{document}

\maketitle

% -----------------------------------------------------------------------
\begin{abstract}
Financial time-series forecasting is commonly optimized with mean squared error (MSE), yet volatility clustering, heavy tails, and regime shifts make a fixed quadratic objective poorly suited. Existing robust losses improve resistance to extreme errors but lack adaptive volatility normalization and explicit directional supervision, while directional objectives such as Generalized Mean Absolute Directional Loss (GMADL) do not integrate volatility scaling, tail adaptation, and noise-aware directional weighting. We introduce Regime-Normalized Adaptive Directional Loss (\textsc{RNAD}), a model-agnostic training objective combining online volatility normalization via batch-scale estimates and an exponential moving average, tail-gated interpolation between quadratic and Charbonnier penalties, and noise-gated directional supervision that attenuates near-zero returns. \textsc{RNAD} requires no architectural changes, adds only a scalar state buffer, and incurs no inference-time overhead. Across nine financial assets, four architectures (PatchTST, iTransformer, N-HiTS, TimeXer), five losses, and three seeds under chronological splits, \textsc{RNAD} achieves the lowest mean RMSE for every backbone, reducing RMSE by 0.086--0.882 units versus the strongest non-\textsc{RNAD} baseline. It also improves MAE and directional accuracy (DA), with the lowest RMSE on all nine assets when paired with PatchTST. Four-step forecasts on US500 and USDJPY improve average DA by 2.39 and 1.41 percentage points, respectively, and reduce flattened RMSE on US500 by 0.3\%. Ablations identify directional supervision as the main contributor, with tail adaptation and noise gating providing complementary, regime-dependent gains. Overall, adaptive, volatility-aware loss design offers a lightweight route to better numerical accuracy and directional consistency across financial forecasting architectures.
\end{abstract}

\medskip
\noindent\textbf{Keywords:} financial time-series forecasting, loss function, volatility normalization, directional forecasting, regime adaptation, deep learning

\medskip
\noindent\textbf{JEL classification:} C45; C53; C58; G17
% -----------------------------------------------------------------------
\clearpage

\section{Introduction}
\label{sec:intro}

Financial forecasting is difficult not because modern models lack
capacity, but because the underlying process is unstable. Asset prices
and returns exhibit time-varying volatility~\parencite{engle1982autoregressive,bollerslev1986generalized},
heavy-tailed shocks~\parencite{mandelbrot1963variation,cont2001empirical},
and regime changes~\parencite{hamilton1989new} that alter both the scale
and the interpretation of forecast residuals. In short-horizon
settings, especially at high frequency, a predicted return that gets the sign wrong can be less useful than a slightly less accurate predicted return with the correct sign. This makes the choice of training
objective central: it must reflect not only the magnitude of the forecast residual, but also the market structure in which the forecast will be used.

Most forecasting systems, however, are still trained with mean-squared
error or related fixed-scale regression losses. These objectives are
convenient, but they implicitly assume a stable residual distribution
and give the same treatment to all errors across regimes. Robust
variants such as Huber or log-cosh reduce sensitivity to large
residuals, yet they remain primarily magnitude-based and do not adapt
to changing volatility~\parencite{huber1964robust,saleh2022logcosh}.
Directional criteria, on the other hand, directly capture sign
correctness, but they are often used only as evaluation metrics or are
applied uniformly even when the realized return is too small to carry
clear economic meaning~\parencite{leitch1991economic,pesaran1992simple,michankow2024gmadl}.
The resulting gap is narrow but important: existing objectives capture
either robustness or direction, but not both in a way that responds to
regime changes.

This paper addresses that gap with \RNAD, a unified loss for
regime-switching financial forecasting. The objective combines
adaptive volatility normalization, a robust magnitude term, and a
directional component that is weighted by the relevance of the
observed return. The aim is to make the learning signal more consistent
with the statistical structure of financial data while remaining
compatible with standard forecasting backbones and requiring no
architectural changes. Conceptually, \RNAD treats volatility, outliers,
and directional ambiguity as properties of the training objective
rather than as separate preprocessing or post hoc evaluation issues.

We evaluate the proposed loss on nine minute-frequency assets spanning
equities, foreign exchange, commodities, cryptocurrencies, and equity
indices, using four forecasting backbones under strict chronological
splits. Across this benchmark, \RNAD achieves the lowest RMSE on every
backbone while also improving MAE and directional accuracy. The
ablation study further shows that the directional component contributes
most of the improvement, while the tail-robust and noise-sensitive
components provide smaller, regime-dependent gains. Taken together,
these results suggest that loss design can materially influence both
forecast accuracy and sign consistency in financial prediction.

The remainder of the paper reviews related work, develops the loss
function, and presents the experimental analysis.

\FloatBarrier
% -----------------------------------------------------------------------

\section{Related Work}
\label{sec:related}

This section situates RNAD within three strands of prior work: robust regression losses, directional prediction in finance, and adaptive or regime-aware objectives. It also reviews the forecasting backbones and evaluation protocols used in the literature, since these choices shape how loss functions are interpreted. Together, the survey highlights the gap that RNAD targets: a loss that is simultaneously robust, scale-aware, and sign-sensitive.

\subsection{Loss Functions for Regression and Time-Series Forecasting}

The squared-error loss (MSE) is the canonical regression criterion,
owing to its connection with the Gaussian log-likelihood and its
closed-form optimum, but its quadratic tail renders it sensitive to
outliers~\parencite{huber1964robust}. The mean absolute error (MAE)
improves robustness at the cost of a non-differentiable origin and
uninformative zero gradients on well-fitted samples. Huber's combined
loss interpolates between L2 and L1 at a fixed transition threshold
$\delta$, trading sensitivity for stability; log-cosh provides a
smooth approximation to MAE with bounded second
derivatives~\parencite{saleh2022logcosh}. Neither criterion adapts its
transition point to the prevailing data scale or volatility regime.

\textcite{barron2019general} introduced a one-parameter family that
subsumes MSE, Cauchy, Welsch, and L1 losses under a single continuous
shape parameter, demonstrating that the loss shape can be tuned to
match the tail behavior of the noise distribution. The Charbonnier
  penalty~\parencite{charbonnier1997deterministic}, originally developed for
edge-preserving image regularization, provides the sub-linear
asymptotic behavior employed here for outlier damping. The tail-gating
mechanism in \RNAD draws conceptual inspiration from both works but
operationalizes the quadratic-to-robust transition via a
runtime-adaptive volatility signal rather than a fixed hyperparameter.

In probabilistic forecasting, quantile regression
losses~\parencite{koenker1978regression} and strictly proper scoring
rules~\parencite{gneiting2007strictly} are useful for uncertainty
estimation, but they do not directly incentivize directional
correctness.

\subsection{Directional Prediction in Financial Forecasting}

\textcite{leitch1991economic} established that
directional accuracy is an economically motivated criterion that is
statistically independent of conventional error measures.
\textcite{pesaran1992simple} proposed a nonparametric test for
directional predictive ability, reinforcing the role of directional
predictive ability in sign-sensitive forecasting.
Together, these results motivate the direct incorporation of
directional objectives into the training procedure. More recently,
\textcite{michankow2024gmadl} proposed the
Generalized Mean Absolute Directional Loss (GMADL), which combines a
magnitude penalty with an explicit directional alignment term.
However, GMADL applies
directional supervision unconditionally---regardless of the economic
significance of the realized return---and lacks volatility
normalization, making it susceptible to gradient noise during
low-volatility regimes and to gradient imbalance across assets with
disparate price levels. The gated directional component of \RNAD
addresses both deficiencies.

Directional objectives have also appeared outside finance, but the
analogies are only partial; \RNAD is tailored specifically to the
regime structure and sign sensitivity of financial forecasting.

\subsection{Regime-Aware and Adaptive Objectives}

Heteroskedasticity in financial returns has been extensively modeled
at the \emph{data} level via ARCH~\parencite{engle1982autoregressive} and
GARCH~\parencite{bollerslev1986generalized} families, which estimate
conditional variance to normalize returns. The volatility
normalization in \RNAD applies an analogous idea directly to the loss
geometry. RevIN~\parencite{kim2022reversible} normalizes time-series inputs
via instance-wise statistics to mitigate non-stationarity and
distribution shift, and Dish-TS~\parencite{fan2023dish} extends this idea
to within-sequence distribution shifts. Multi-task uncertainty
weighting~\parencite{kendall2018multi} also shows that online variance
estimates can balance gradient contributions.
Complementarily, RADIAN introduces regime adaptation at the decoder
level~\parencite{Saidd2026RADIAN}, whereas \RNAD performs regime
normalization at the loss level.

\subsection{Neural Forecasting Architectures}

WaveNet~\parencite{oord2016wavenet} and DeepAR~\parencite{salinas2020deepar}
established canonical sequence-modeling baselines. N-BEATS~\parencite{oreshkin2020nbeats}
showed the strength of stacked
decomposition without recurrence. \textcite{vaswani2017attention}
introduced the transformer architecture, which later became
the dominant backbone for long-horizon forecasting. In this paper,
PatchTST~\parencite{patchtst}, iTransformer~\parencite{itransformer},
N-HiTS~\parencite{challu2023nhits}, and TimeXer~\parencite{timexer2024} provide
the four evaluation backbones, and \textcite{zeng2023dlinear}
demonstrate that simpler models can remain competitive.

\subsection{Financial Forecasting Evaluation and Benchmarks}

Sound evaluation of financial forecasters requires chronological
splits and replication across random seeds to guard against
initialization artifacts~\parencite{makridakis2022m5}. The
Diebold--Mariano test~\parencite{diebold1995comparing}, the Model
Confidence Set~\parencite{hansen2011model}, and approximately normal
nested-model tests~\parencite{clark2007approximately} provide standard
frameworks for comparing forecast accuracy.
Controlled multi-horizon comparisons across forecasting architectures
further clarify the role of benchmark design~\parencite{Saidd2026Benchmark}.

\paragraph{Positioning.}
Existing regression losses used in financial forecasting typically
optimize only a subset of the properties desirable under noisy and
nonstationary market conditions. MSE is sensitive to outliers and
lacks directional awareness, while robust alternatives such as Huber
and log-cosh improve tail behavior but remain stateless and scale
fixed. GMADL incorporates directional sensitivity, yet it does not
provide adaptive normalization or online state tracking. In contrast,
\RNAD jointly integrates volatility normalization, directional awareness,
tail robustness, online statefulness, noise gating, and adaptive
scaling within a unified objective formulation.

\FloatBarrier
% -----------------------------------------------------------------------
\section{The \RNAD Loss Function}
\label{sec:method}

This section formalizes the loss used throughout the paper. After defining the forecasting notation, it develops the volatility-normalized magnitude term, the gated directional term, and the final batch objective. The presentation is organized to make the optimization geometry and the runtime statefulness of RNAD explicit before turning to implementation details.

\subsection{Notation and Problem Formulation}

Consider one-step-ahead forecasting of a univariate close-price series
$\{y_t\}_{t=1}^{T}$, where $y_t \in \mathbb{R}_{>0}$ denotes the close
price at time $t$. For an example whose input ends at time $t_b$, the
forecasting model produces
\[
\hat{y}_{b}=f_\theta(\mathbf{x}_{t_b-L+1:t_b}),\qquad
y_b=y_{t_b+1},\qquad y_{\mathrm{prev},b}=y_{t_b}.
\]
The input therefore ends at $t_b$, while the target is the next close
and is not part of the input. In implementation, both the input
features and the target close series are standardized using
training-split $z$-score statistics before the loss is evaluated;
predictions are inverse-transformed only for raw-scale reporting.

For each mini-batch example $b$, define:
\begin{align}
  e_b     &\;=\; \hat{y}_b - y_b,
          && \text{(forecast residual),}
  \label{eq:residual}\\
  r_b     &\;=\; y_b - y_{\mathrm{prev},b},
          && \text{(realized one-step return),}
  \label{eq:realized}\\
  \hat{r}_b &\;=\; \hat{y}_b - y_{\mathrm{prev},b},
          && \text{(predicted one-step return).}
  \label{eq:predicted-return}
\end{align}
Here $b\in\{1,\ldots,B\}$ indexes examples within a mini-batch of size
$B$. All three quantities in
Eqs.~\eqref{eq:residual}--\eqref{eq:predicted-return} are computable
from the current prediction and the target window; the model input
itself contains information only through $t_b$, so the loss introduces
no look-ahead into forecasting.

\subsection{Adaptive Volatility Normalization}
\label{ssec:normalization}

A shared volatility scale $s > 0$ underlies all subsequent
computations. It blends two complementary estimators: a batch-wise
instantaneous estimate that responds quickly to volatility spikes,
and an EMA that retains regime-level memory across gradient steps.

\paragraph{Batch-wise scale.}
Given a mini-batch of realized returns $\{r_b\}_{b=1}^{B}$,
the batch-wise scale is defined as
\begin{equation}
  s^{\mathrm{batch}}
  = \sqrt{\frac{1}{B}\sum_{b=1}^{B}r_b^2 + \varepsilon},
  \qquad \varepsilon = 10^{-8}.
  \label{eq:batch-scale}
\end{equation}
This is the root-mean-square (RMS) of realized returns, which
approximates the conditional standard deviation under zero-mean
innovations. The regularizer $\varepsilon$ prevents division by zero
during sustained flat-price periods.

\paragraph{EMA scale.}
To capture regime-level volatility persistence, a running exponential
moving average is maintained:
\begin{equation}
  \widetilde{s}
  = \rho\,\bar{s} + (1-\rho)\,s^{\mathrm{batch}},
  \qquad \rho = 0.985,
  \label{eq:ema-scale}
\end{equation}
where $\bar{s}$ is the buffer value at the start of the forward pass
and is initialized to $1.0$. The effective memory
window spans approximately $1/(1-\rho) = 67$ gradient steps, which
is sufficient to track macro-level regime transitions while remaining
responsive to sustained volatility shifts.

\paragraph{Composite scale.}
The final scale is the geometric mean of the two estimates:
\begin{equation}
  s
  = \max\!\left\{\sqrt{s^{\mathrm{batch}}\widetilde{s}+\varepsilon},
                 \varepsilon\right\}.
  \label{eq:composite-scale}
\end{equation}
The outer maximum is the implementation's divisor guard. Taking the
geometric mean ensures that $s$ responds promptly to volatility spikes
via $s^{\mathrm{batch}}$ while being anchored to the prevailing regime
level via $\widetilde{s}$, without
tracking transient noise. The normalized quantities used throughout
are:
\begin{equation}
  u_b = \frac{e_b}{s},
  \qquad
  z_b = \frac{r_b}{s},
  \qquad
  \hat{z}_b = \frac{\hat{r}_b}{s},
  \label{eq:normalized}
\end{equation}
where $u_b$ is the volatility-normalized residual and $z_b$,
$\hat{z}_b$ are the normalized realized and predicted returns,
respectively. This normalization removes the spurious coupling between
gradient magnitude and asset price level; without it, high‑priced
assets can generate gradients much larger than low-priced ones, making
a single hyperparameter configuration less transferable across asset
classes (cf.\ Section~\ref{ssec:rationale}).

\emph{Implementation note.} The codebase standardizes all input
features and the target close series using training-split statistics
before evaluating the loss; the notation above is written on that
standardized target scale, and raw prices are restored only for
reporting.

\begin{remark}
\normalfont
The EMA update in Eq.~\eqref{eq:ema-scale} is applied only during
training. During validation and testing, $\widetilde{s}$ is set to the
frozen buffer $\bar{s}$; the current batch scale is still used for
normalization, but it does not update persistent state. Checkpoint-
resume pipelines should therefore persist $\bar{s}$ alongside model
parameters.
\end{remark}

\subsection{Tail-Robust Magnitude Term}
\label{ssec:magnitude}

The magnitude component smoothly interpolates between a quadratic
kernel and the sub-linear Charbonnier penalty used in robust
estimation~\parencite{huber1964robust,charbonnier1997deterministic}. The
former preserves sensitivity for well-predicted samples, whereas the
latter limits the growth of the penalty during tail events.

\paragraph{Tail gate.}
Let $\sigma(x) = (1+e^{-x})^{-1}$ denote the logistic sigmoid. The
interpolation weight is
\begin{equation}
  g_b
  = \sigma\!\left(\frac{|u_b| - \tau_{\mathrm{mag}}}
                        {\tau_{\mathrm{temp}}+\varepsilon}\right),
  \label{eq:tail-gate}
\end{equation}
where $\tau_{\mathrm{mag}} = 1.1$ is the transition midpoint in units
of $s$ and $\tau_{\mathrm{temp}} = 0.3$ controls the sharpness of
the transition. Tail gating prevents rare shock events from dominating
optimization: unlike a hard threshold, the smooth transition preserves
gradient informativeness in the interior while bounding gradient norms
in the tails (cf.\ Section~\ref{ssec:rationale}). When
$|u_b| \ll \tau_{\mathrm{mag}}$, we have $g_b \approx 0$ (quadratic
regime); when $|u_b| \gg \tau_{\mathrm{mag}}$, $g_b \approx 1$
(Charbonnier regime). The logistic transition avoids the gradient
discontinuity of the Huber threshold.

\paragraph{Kernel definitions.}
The quadratic and Charbonnier kernels are:
\begin{align}
  \ell_b^{\mathrm{L2}}
  &= \tfrac{1}{2}u_b^2,
  \label{eq:l2-kernel}\\[2pt]
  \ell_b^{\mathrm{charb}}
  &= \sqrt{u_b^2 + \varepsilon_c^2} - \varepsilon_c,
  \qquad \varepsilon_c = 10^{-3}.
  \label{eq:charb-kernel}
\end{align}
The offset $\varepsilon_c$ ensures differentiability at $u_b = 0$.
As $|u_b| \to \infty$, $\ell_b^{\mathrm{charb}} \approx |u_b|$
(linear growth), whereas $\ell_b^{\mathrm{L2}} = \tfrac12u_b^2$ grows
without bound, amplifying the influence of extreme residuals.

\paragraph{Blended magnitude loss.}
The final magnitude term is:
\begin{equation}
  \ell_b^{\mathrm{mag}}
  = (1 - g_b)\,\ell_b^{\mathrm{L2}}
  + g_b\,\ell_b^{\mathrm{charb}}.
  \label{eq:mag-loss}
\end{equation}
Because the gates depend on $|u_b|$ and $|z_b|$, the full objective
is piecewise smooth rather than globally $C^\infty$; it is
differentiable almost everywhere, with non-differentiable points only
at $u_b = 0$ and $z_b = 0$. Away from those measure-zero points,
the derivative with respect to $u_b$ transitions from approximately
$u_b$ near the origin to approximately $\mathrm{sgn}(u_b)$ in the
tails, bounding the influence of tail observations on parameter
updates.

\subsection{Directional Term with Noise Gating}
\label{ssec:directional}

The directional component penalizes sign disagreement between the
predicted and realized return, following the motivation for
direction-sensitive forecast evaluation~\parencite{leitch1991economic,
pesaran1992simple}. A smooth gate downweights the penalty on
economically small returns.

\paragraph{Smooth sign encoding.}
Both returns are mapped to $(-1, +1)$ via a scaled hyperbolic tangent:
\begin{equation}
  d_b^{\mathrm{true}} = \tanh(\beta\,z_b),
  \qquad
  d_b^{\mathrm{pred}} = \tanh(\beta\,\hat{z}_b),
  \qquad
  \beta = 4.5.
  \label{eq:tanh-sign}
\end{equation}
The sharpness parameter $\beta$ controls the transition width around
zero. At $\beta = 4.5$, a normalized return $|z_b| = 0.5$ is encoded
as $|\tanh(2.25)| \approx 0.978$, rendering the encoding near-binary
for moderate returns while remaining differentiable at the origin.

\paragraph{Directional alignment score.}
The per-sample alignment is:
\begin{equation}
  a_b
  = d_b^{\mathrm{true}} \cdot d_b^{\mathrm{pred}}
  \;\in\; [-1,\,1].
  \label{eq:dir-score}
\end{equation}
Perfect directional agreement ($\hat{z}_b$ and $z_b$ share sign)
gives $a_b \to +1$; perfect disagreement gives $a_b \to -1$.

\paragraph{Noise gate.}
A smooth sigmoid gate downweights directional supervision when the
realized return is negligible relative to the current volatility:
\begin{equation}
  w_b = \sigma\!\left(\frac{|z_b| - \tau_{\mathrm{noise}}}
                              {\tau_{\mathrm{noise,temp}}+\varepsilon}\right),
  \qquad
  \tau_{\mathrm{noise}} = 0.1.
  \label{eq:noise-gate}
\end{equation}
This gate focuses directional supervision on economically meaningful
returns; near‑zero returns can otherwise contribute noisy, potentially
misleading sign gradients that destabilize learning in low‑volatility
regimes (cf.\ Section~\ref{ssec:rationale}). The gate temperature is
fixed at $\tau_{\mathrm{noise,temp}} = 0.04$. Both constants are
expressed in normalized units and are held fixed across all assets;
no per‑asset calibration is applied. Smaller returns receive
continuously smaller directional weights rather than a binary on/off
suppression.

\paragraph{Directional penalty.}
Using softplus for numerical stability, the directional loss is:
\begin{equation}
  \ell_b^{\mathrm{dir}}
  = w_b \cdot \mathrm{softplus}\!\left(-\kappa\,a_b\right),
  \qquad
  \mathrm{softplus}(x) = \ln(1 + e^x),
  \qquad
  \kappa = 4.5.
  \label{eq:dir-loss}
\end{equation}
For perfect alignment ($a_b = 1$): $\ell_b^{\mathrm{dir}} =
\mathrm{softplus}(-4.5) \approx 0.011$. For perfect disagreement
($a_b = -1$): $\ell_b^{\mathrm{dir}} = \mathrm{softplus}(4.5)
\approx 4.51$. This asymmetry strongly penalizes directional errors
while imposing negligible cost on correct predictions, creating a
well-defined decision boundary around the sign of $\hat{z}_b$.

\subsection{Full Objective}
\label{ssec:full-loss}

\begin{figure}[!htbp]
\centering
\includegraphics[width=0.95\textwidth]{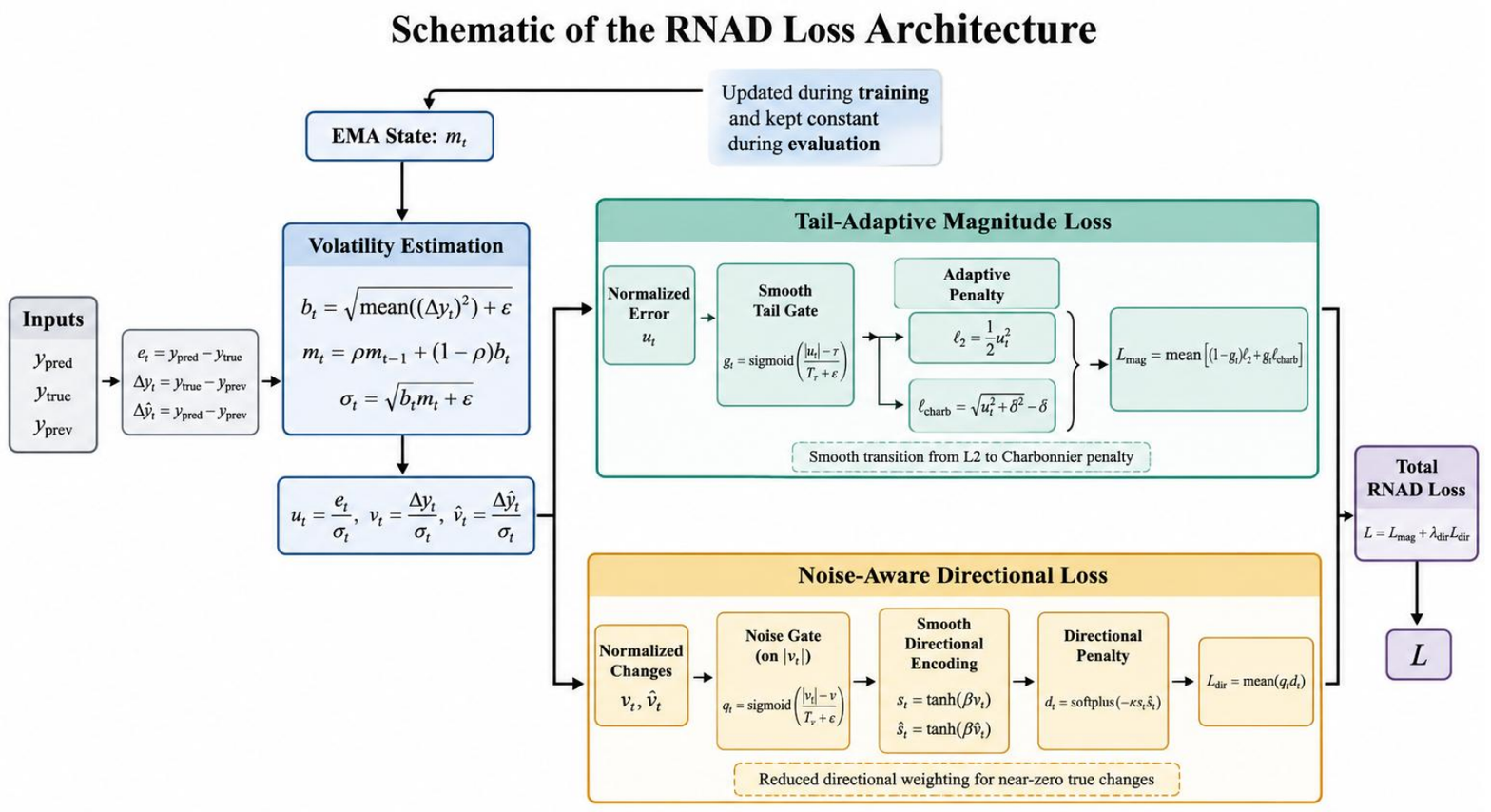}
\caption{\textbf{Schematic of the RNAD loss architecture.} The diagram illustrates EMA-based volatility estimation and normalization, followed by two parallel loss branches. The tail-adaptive magnitude branch smoothly blends an L2 penalty with a Charbonnier-style robust penalty according to the normalized error magnitude. The noise-aware directional branch uses a smooth gate based on the true normalized change to weight the directional penalty. The two components are combined into the total objective, with the directional loss scaled by $\lambda_{\mathrm{dir}}$. The EMA state is updated during training and remains unchanged during evaluation.}
\label{fig:architecture}
\end{figure}

The per-sample \RNAD loss is:
\begin{equation}
  \mathcal{L}_b^{\RNAD}
  = \ell_b^{\mathrm{mag}}
  + \lambda_{\mathrm{dir}}\,\ell_b^{\mathrm{dir}},
  \qquad
  \lambda_{\mathrm{dir}} = 0.5,
  \label{eq:rnad-sample}
\end{equation}
and the mini-batch training objective averages over the batch:
\begin{equation}
  \mathcal{L}^{\RNAD}
  = \frac{1}{B}\sum_{b=1}^{B}\mathcal{L}_{b}^{\RNAD}.
  \label{eq:rnad-batch}
\end{equation}
The EMA buffer $\bar{s}$ is the only persistent state. During training, it is updated once per forward pass before the loss is returned, and the current batch is normalized using the post-update estimate $\widetilde{s}$. Consequently, the volatility estimate used in Eqs.~\eqref{eq:batch-scale}--\eqref{eq:rnad-sample} incorporates the current batch statistics and the updated EMA state. During evaluation, the EMA state remains unchanged. Figure~\ref{fig:architecture} summarizes this loss architecture: it shows how the shared normalization feeds the magnitude and directional branches before their combination, but it is not intended to specify execution order.

\FloatBarrier

During validation and testing the buffer is frozen, so no evaluation-
set statistics feed back into the training state (cf.\ Remark~1). All
remaining quantities in
Eqs.~\eqref{eq:tail-gate}--\eqref{eq:rnad-sample} are computed solely
from the current batch. Algorithm~\ref{alg:rnad} supplies the
corresponding computational execution order, including coercion,
normalization, branch evaluation, loss assembly, and the
training/validation state transition. A stateless diagnostic variant
of the loss is documented in Section~\ref{sec:reproducibility}.
Table~\ref{tab:hyperparams} lists all loss-specific constants, and
Section~\ref{sec:reproducibility} summarizes the full backbone and
training settings.

\FloatBarrier
\begin{breakablealgorithm}
\hrule height 1pt
\vspace{2pt}
\captionof{algorithm}{\textbf{RNAD forward pass (one mini-batch)} Implements
Eqs.~\eqref{eq:batch-scale}--\eqref{eq:rnad-batch}. Phases~0--4 are
stateless; only Phase~5 mutates persistent state, and only in training mode.}
\label{alg:rnad}
\vspace{2pt}
\hrule height 0.5pt
\begingroup
\small
\begin{algorithmic}[1]

\Require predictions $\hat{\bm y}\in\mathbb{R}^{B}$;
         targets $\bm y\in\mathbb{R}^{B}$;
         previous targets $\bm y_{\mathrm{prev}}\in\mathbb{R}^{B}$
\Require constants
         $\Theta=\bigl(\lambda_{\mathrm{dir}},\tau_{\mathrm{mag}},\tau_{\mathrm{temp}},
         \varepsilon_c,\beta,\kappa,\tau_{\mathrm{noise}},
         \tau_{\mathrm{noise,temp}},\rho,\varepsilon\bigr)$
         (Table~\ref{tab:hyperparams})
\Require EMA volatility buffer $\bar s\in\mathbb{R}_{>0}$,
         initialised to $1$ and serialised in checkpoints
\Ensure  scalar loss $\mathcal{L}^{\mathrm{RNAD}}$;
         (training mode only) refreshed state $\bar s$

\algphase{Phase 0 --- coercion and state initialisation}
\State $\begin{aligned}
       \bm y &\gets \mathrm{cast}(\bm y,\,\mathrm{dtype}(\hat{\bm y}),\,
                                  \mathrm{device}(\hat{\bm y}));\\[-0.15ex]
       \bm y_{\mathrm{prev}} &\gets
        \mathrm{cast}(\bm y_{\mathrm{prev}},\,\mathrm{dtype}(\hat{\bm y}),\,
                      \mathrm{device}(\hat{\bm y}))
       \end{aligned}$
\If{$\bar s$ is undefined} \State $\bar s \gets 1$ \EndIf

\algphase{Phase 1 --- residuals and return-like deltas}
\State $e_b \gets \hat y_b - y_b$
       \hfill \Comment{Eq.~\eqref{eq:residual}}
\State $r_b \gets y_b - y_{\mathrm{prev},b}$
       \hfill \Comment{Eq.~\eqref{eq:realized}}
\State $\hat r_b \gets \hat y_b - y_{\mathrm{prev},b}$
       \hfill \Comment{Eq.~\eqref{eq:predicted-return}}
\Statex \hspace{1em}\footnotesize all three are computed on the standardized
       target scale; predictions are inverse-transformed only for reporting

\algphase{Phase 2 --- composite volatility scale}
\State $\begin{aligned}
       s^{\mathrm{batch}} &\gets
        \sqrt{\dfrac{1}{B}\sum_{b=1}^{B} r_b^{2} \;+\; \varepsilon}
       \end{aligned}$
       \hfill \Comment{Eq.~\eqref{eq:batch-scale}}
\If{training mode}
  \State $\tilde s \gets \rho\,\bar s + (1-\rho)\,s^{\mathrm{batch}}$
         \hfill \Comment{Eq.~\eqref{eq:ema-scale}}
\Else
  \State $\tilde s \gets \bar s$
         \hfill \Comment{frozen buffer; no evaluation-set statistics}
\EndIf
\State $\begin{aligned}
       s &\gets \max\!\left\{\sqrt{\,s^{\mathrm{batch}}\cdot\tilde s
        \;+\;\varepsilon\,},\;\varepsilon\right\}
       \end{aligned}$
       \hfill \Comment{Eq.~\eqref{eq:composite-scale}}
\Statex \hspace{1em}\footnotesize the inner $\max$ is a divisor guard;
       $\tilde s$ is treated as a constant, so no gradient flows through $s$

\algphase{Phase 3 --- volatility-normalised quantities}
\State $\begin{aligned}
       u_b &\gets e_b/s;\qquad
       z_b \gets r_b/s;\qquad
       \hat z_b \gets \hat r_b/s
       \end{aligned}$
       \hfill \Comment{Eq.~\eqref{eq:normalized}}

\algphase{Phase 4a --- tail-gated magnitude term}
\For{$b=1,\dots,B$}
  \State $\begin{aligned}
          g_b &\gets \sigma\!\left(
          \dfrac{|u_b|-\tau_{\mathrm{mag}}}
                {\tau_{\mathrm{temp}}+\varepsilon}\right)
         \end{aligned}$
         \hfill \Comment{Eq.~\eqref{eq:tail-gate}}
  \State $\ell_b^{\mathrm{L2}} \gets \tfrac{1}{2}\,u_b^{2}$
         \hfill \Comment{Eq.~\eqref{eq:l2-kernel}}
  \State $\ell_b^{\mathrm{charb}} \gets
          \sqrt{u_b^{2}+\varepsilon_c^{2}}-\varepsilon_c$
         \hfill \Comment{Eq.~\eqref{eq:charb-kernel}}
  \State $\ell_b^{\mathrm{mag}} \gets
          (1-g_b)\,\ell_b^{\mathrm{L2}} + g_b\,\ell_b^{\mathrm{charb}}$
         \hfill \Comment{Eq.~\eqref{eq:mag-loss}}
\EndFor
\State $\mathcal{L}^{\mathrm{mag}} \gets
        \dfrac{1}{B}\sum_{b=1}^{B}\ell_b^{\mathrm{mag}}$

\algphase{Phase 4b --- noise-gated directional term}
\For{$b=1,\dots,B$}
  \State $\begin{aligned}
          w_b &\gets \sigma\!\left(
          \dfrac{|z_b|-\tau_{\mathrm{noise}}}
                {\tau_{\mathrm{noise,temp}}+\varepsilon}\right)
         \end{aligned}$
         \hfill \Comment{Eq.~\eqref{eq:noise-gate}}
  \State $d_b^{\mathrm{true}} \gets \tanh(\beta\,z_b);\quad
         d_b^{\mathrm{pred}} \gets \tanh(\beta\,\hat z_b)$
         \hfill \Comment{Eq.~\eqref{eq:tanh-sign}}
  \State $a_b \gets d_b^{\mathrm{true}}\cdot d_b^{\mathrm{pred}}
          \in [-1,+1]$
         \hfill \Comment{Eq.~\eqref{eq:dir-score}}
  \State $\ell_b^{\mathrm{dir}} \gets
          w_b\cdot\mathrm{softplus}(-\kappa\,a_b)$
         \hfill \Comment{Eq.~\eqref{eq:dir-loss}}
\EndFor
\State $\mathcal{L}^{\mathrm{dir}} \gets
        \dfrac{1}{B}\sum_{b=1}^{B}\ell_b^{\mathrm{dir}}$

\algphase{Phase 5 --- assembly and state commit}
\State $\mathcal{L}^{\mathrm{RNAD}} \gets
        \mathcal{L}^{\mathrm{mag}} + \lambda_{\mathrm{dir}}\,
        \mathcal{L}^{\mathrm{dir}}$
       \hfill \Comment{Eq.~\eqref{eq:rnad-batch}}
\If{training mode}
  \State $\bar s \gets \mathrm{detach}(\tilde s)$
         \hfill \Comment{state write; detached from the autograd graph}
\EndIf
\State \Return $\bigl(\mathcal{L}^{\mathrm{RNAD}},\;\bar s\bigr)$

\end{algorithmic}
\endgroup
\vspace{2pt}
\hrule height 1pt
\end{breakablealgorithm}
\FloatBarrier

Algorithm~\ref{alg:rnad} performs $O(B)$ elementwise operations per call,
holds a single scalar buffer, and adds no synchronisation barrier; it
therefore introduces no measurable inference overhead and negligible
training overhead (Table~\ref{tab:overhead}).

\begin{figure}[!http]
\centering
\includegraphics[width=0.95\textwidth]{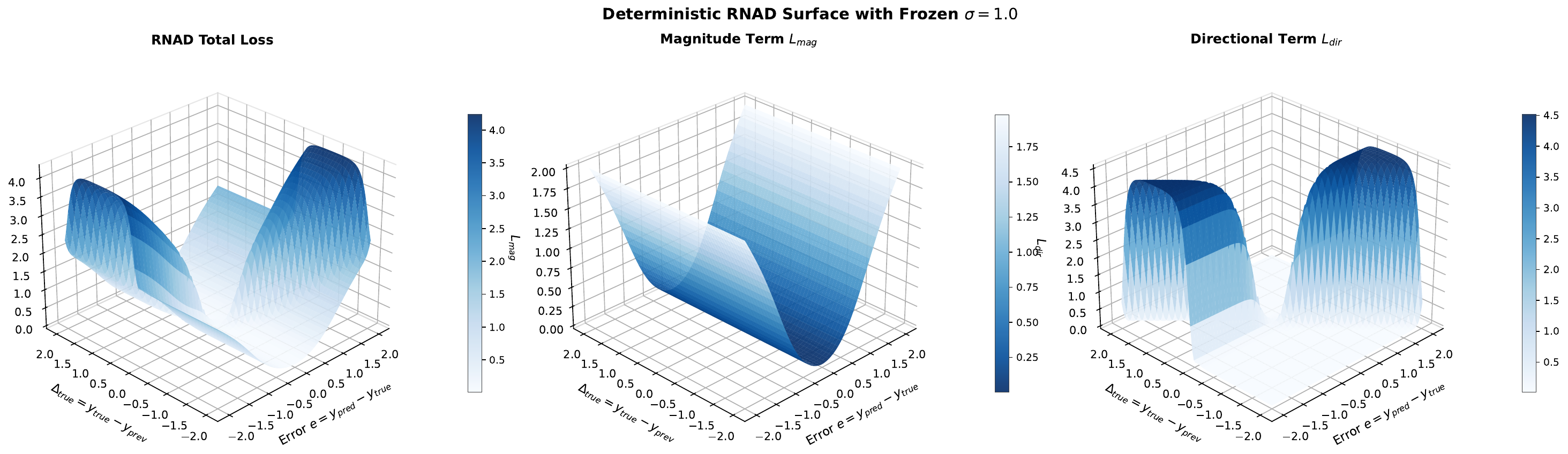}
\caption{\textbf{RNAD loss surface.} The surface combines a quadratic basin for small errors, robust tail flattening for large residuals, and directional penalties when predicted and realized signs disagree.}
\label{fig:rnad-surface}
\end{figure}

With that execution order established, Fig.~\ref{fig:rnad-surface}
visualizes the optimization geometry produced by the combined loss:
the interaction between normalized error and directional alignment.

\FloatBarrier

\subsection{Mechanistic Rationale}
\label{ssec:rationale}

Figure~\ref{fig:rnad-surface} provides the geometric view of the
objective, while the component analysis below explains which failure
mode of standard losses each part of \RNAD targets.

\begin{itemize}
\item \textbf{Volatility normalization} (Eq.~\ref{eq:composite-scale},
  Phase~2 of Algorithm~\ref{alg:rnad})
  removes the spurious coupling between gradient magnitude and asset
  price level. Without normalization, high-priced assets
  (BTCUSD $\sim$\$21{,}000) generate gradients orders of magnitude
  larger than low-priced assets (AUDUSD $\sim$0.65), preventing a
  single hyperparameter configuration from being applicable across
  asset classes.

\item \textbf{Tail gating} (Eq.~\ref{eq:tail-gate}, Phase~4a)
  prevents rare shock events from dominating optimization. Unlike
  Huber's hard threshold, the smooth transition preserves gradient
  informativeness within the interior of the residual distribution
  while bounding gradient norms in the tails, improving robustness
  without sacrificing sensitivity.

\item \textbf{Directional learning} (Eq.~\ref{eq:dir-loss}, Phase~4b)
  explicitly incentivizes sign correctness, addressing MSE's
  structural inability to enforce directional
  accuracy~\parencite{leitch1991economic,pesaran1992simple}. As analyzed
  in Section~\ref{ssec:coupling}, this coupling between sign and
  magnitude objectives also reduces RMSE.

\item \textbf{Noise gating} (Eq.~\ref{eq:noise-gate}, Phase~4b)
  focuses directional supervision on economically meaningful returns.
  Near-zero returns contribute noisy, potentially misleading sign
  gradients that can destabilize learning in low-volatility regimes
  such as foreign exchange markets (see ablation results in
  Table~\ref{tab:ablation}).
\end{itemize}

The experimental setup required to evaluate these mechanisms is
described in the following section.

\FloatBarrier
% -----------------------------------------------------------------------

\section{Experimental Setup}
\label{sec:setup}

This section specifies the data universe, preprocessing pipeline, baselines, backbone configurations, and metrics used to evaluate RNAD. These choices are central because the loss is designed to operate across assets with very different volatility scales under strict chronological validation. The setup is therefore described in enough detail to make the benchmark reproducible and to clarify how the reported gains should be interpreted.

\subsection{Datasets and Assets}

We evaluate on nine financial assets spanning five market classes
(Table~\ref{tab:data-summary}): equities (AAPL, DAX30, FTSE100),
foreign exchange (AUDUSD, USDJPY), cryptocurrencies (BTCUSD, ETHUSD),
equity indices (US500), and commodities (XAUUSD). All series consist
of minute-frequency OHLCV data. Total sample sizes range from
15{,}673 (AAPL) to 68{,}536 (USDJPY), spanning multiple market
regimes and volatility cycles. Realized volatility proxies
(training-set RMS returns) vary by two orders of magnitude across
assets, from USDJPY ($9.6 \times 10^{-4}$) to ETHUSD
($8.5 \times 10^{-3}$), providing strong motivation for the
cross-asset normalization mechanism.

\paragraph{Chronological split protocol.}
All splits are strictly chronological with no shuffling: $80\%$
training, $10\%$ validation, $10\%$ test. This protocol eliminates
look-ahead bias, preserves temporal autocorrelation structure, and
evaluates generalization to the most recent---and typically the most
distributional-shift-prone---period of each series, following
established best practice~\parencite{makridakis2022m5,zeng2023dlinear}.

\begin{table}[!htbp]
\centering
\caption{Summary of the nine assets used in the benchmark. All series share the same OHLCV-plus-indicator feature set, a close-price target, and an $80/10/10$ chronological split; the volatility proxy is the training-set RMS return used to initialize the EMA state.}
\label{tab:data-summary}
\small
\begin{tabularx}{\textwidth}{X l r r r r l}
\toprule
Asset   & Market Type    & Total     & Train      & Val       & Test      & Vol.\ Proxy \\
\midrule
AAPL    & Equity         & 15{,}673  & 12{,}538   & 1{,}567   & 1{,}568   & 0.00616 \\
AUDUSD  & Forex          & 68{,}535  & 54{,}828   & 6{,}853   & 6{,}854   & 0.00127 \\
BTCUSD  & Crypto         & 62{,}793  & 50{,}234   & 6{,}279   & 6{,}280   & 0.00653 \\
DAX30   & Equity Index   & 57{,}783  & 46{,}226   & 5{,}778   & 5{,}779   & 0.00233 \\
ETHUSD  & Crypto         & 62{,}783  & 50{,}226   & 6{,}278   & 6{,}279   & 0.00847 \\
FTSE100 & Equity Index   & 56{,}767  & 45{,}413   & 5{,}676   & 5{,}678   & 0.00197 \\
US500   & Equity Index   & 57{,}665  & 46{,}132   & 5{,}766   & 5{,}767   & 0.00200 \\
USDJPY  & Forex          & 68{,}536  & 54{,}828   & 6{,}853   & 6{,}855   & 0.00096 \\
XAUUSD  & Commodity      & 65{,}093  & 52{,}074   & 6{,}509   & 6{,}510   & 0.00164 \\
\bottomrule
\end{tabularx}
\end{table}

\FloatBarrier

\subsection{Feature Engineering and Preprocessing}

All models receive the same causally valid feature set, computed
exclusively from observations available at or before time $t$:
OHLCV bars; MACD (line, signal, histogram); RSI-14; EMA-9; and
Bollinger Bands (SMA-20, upper band, lower band). The 13-column feature
vector is ordered as [open, high, low, close, volume, macd,
macd\_signal, macd\_hist, rsi\_14, ema\_9, bb\_middle, bb\_upper,
bb\_lower]. The input window consists of the $L=24$ most recent
observations $\mathbf{x}_{t-23}, \dots, \mathbf{x}_t$, and the model is
trained to forecast the \emph{next} close price $y_{t+1}$ (i.e., the
close at time $t+1$, which is \emph{not} part of the input). Thus the
target is the future close price, while the close channel at index~3 in
the input represents the already observed close prices up to time $t$.

Both the input features and the target close-price series are
standardized using $z$-score statistics ($\mu$, $\sigma$) computed on
the training split alone and applied identically to the validation and
test splits. The fitted target scaler is retained to inverse-transform
predictions before computing raw-scale RMSE, MAE, and directional
accuracy. The forecasting window is fixed at $L = 24$ input steps with
an output horizon of $H = 1$ step ahead across all experiments.

\subsection{Baseline Loss Functions}

We compare \RNAD against four established loss functions. All
baselines are evaluated under the identical chronological split
protocol, training budget, optimisation settings, and evaluation
metrics as \RNAD. To guarantee a fair comparison, every baseline
hyperparameter that can materially influence performance was
optimised on the validation split using the same procedure.

\begin{itemize}
\item \textbf{MSE:} Standard mean-squared error; contains no tunable
  hyperparameters.

\item \textbf{Huber:} Fixed-threshold interpolation
  between quadratic and linear regimes~\parencite{huber1964robust}. The
  threshold $\delta$ was tuned via grid search over
  $\{0.1, 0.5, 1.0, 2.0, 5.0\}$; the value $\delta = 1.0$ yielded
  the lowest validation RMSE across the majority of
  backbone--asset combinations and was therefore adopted uniformly.

\item \textbf{log-cosh:} Smooth approximation to MAE with bounded
  second derivatives~\parencite{saleh2022logcosh}. Contains no tunable
  hyperparameters.

\item \textbf{GMADL:} Combined
  magnitude and directional loss without volatility normalization or
  noise gating~\parencite{michankow2024gmadl}. The weighting parameters
  were optimised for the current datasets via a grid search over
  $\alpha \in \{0.1, 0.5, 1.0\}$ and $\beta \in \{1.0, 5.0, 10.0\}$
  using the validation split, selecting the configuration with lowest
  validation RMSE. The optimal values were $\alpha = 0.5$,
  $\beta = 5.0$.
\end{itemize}

\subsection{Forecasting Backbones}

The four evaluation backbones are:
\begin{itemize}
\item \textbf{PatchTST}~\parencite{patchtst}: Patch-based transformer with
  channel-independent self-attention and RevIN normalization;
  $L = 24$, patch length $16$, stride $8$ (two patches),
  $d_{\mathrm{model}} = 128$, $d_{\mathrm{ff}} = 256$,
  $4$ heads, $3$ encoder layers, dropout $0.05$,
  fc-dropout $0.05$, and head-dropout $0.0$.
\item \textbf{iTransformer}~\parencite{itransformer}: Inverted transformer
  with a 24-step linear inverted embedding, $d_{\mathrm{model}} = 128$,
  $d_{\mathrm{ff}} = 256$, $8$ heads, $3$ encoder layers, dropout
  $0.05$, and GELU activation.
\item \textbf{N-HiTS}~\parencite{challu2023nhits}: Neural hierarchical
  interpolation with $3$ stacks, $2$ blocks per stack, $2$ MLP layers
  per block, $n_{\mathrm{hidden}} = 256$, max pooling, kernel sizes
  $[2,2,2]$, downsampling factors $[4,2,1]$, linear interpolation,
  dropout $0.05$, ReLU activation, no batch normalization, and no
  shared weights.
\item \textbf{TimeXer}~\parencite{timexer2024}: Patch-based transformer with patch length
  $8$ (three non-overlapping target patches over $L=24$),
  $d_{\mathrm{model}} = 128$, $d_{\mathrm{ff}} = 256$,
  $8$ heads, $2$ encoder layers, dropout $0.05$,
  factor $5$, GELU activation, and \texttt{use\_norm=true}.
\end{itemize}
All backbones forecast the close channel (index 3) from the same
13-feature input vector. These architectures span transformer,
inverted-attention, hierarchical interpolation, and patch-based
cross-attention paradigms, providing a rigorous test of loss-level
generalization across diverse inductive biases.

\subsection{Multi‑Step Forecasting Setup}
\label{sec:multistep-setup}

To evaluate whether \RNAD's benefits persist in multi‑step prediction,
PatchTST was trained to forecast the next \(H = 4\) close‑price
observations on the US500 and USDJPY assets. The input window remains
\(L = 24\) time steps, and the model outputs a vector of four
predictions. The output horizon is appended to the backbone’s
projection layer without any further architectural changes. Training
uses the same optimization settings, batch size (\(B = 64\)), seed
(178), and 80/10/10 chronological split described in
Sections~\ref{sec:setup} and~\ref{sec:reproducibility}. The
validation‑set RMSE is computed over the flattened set of all
\(4 \times N\) validation samples, and the checkpoint with the best
flattened validation RMSE is retained for testing.

Performance is reported as per‑step root mean squared error (RMSE) and
directional accuracy (DA), together with the flattened RMSE computed
over all four steps and the arithmetic mean of the four horizon‑
specific directional accuracies.
\section{Implementation Details and Reproducibility}
\label{sec:reproducibility}

To ensure reproducibility, we fix the exact backbone, optimization,
and deterministic settings used throughout the benchmark. The feature
order and target index are identical across all runs, and the same
configuration file drives every experiment.

\subsection{Backbone Configurations}

To ensure a fair comparison across architectures, all forecasting
backbones were trained under a unified experimental setting. Each backbone
received the same 24-step historical input window constructed from 13
standardized market features and was tasked with predicting the closing
price channel (feature index 3). The complete backbone-specific
hyperparameter settings are summarized in
Table~\ref{tab:architecture-config}.

\begin{table}[t]
\centering
\caption{Configuration summary for the four forecasting backbones. The table lists the main architecture settings and the retained implementation options used in the benchmark.}
\label{tab:architecture-config}
\small
\begin{tabularx}{\textwidth}{l>{\raggedright\arraybackslash}X>{\raggedright\arraybackslash}X}
\toprule
Backbone & Exact configuration & Additional settings \\
\midrule

PatchTST &
3 encoder layers; 4 attention heads;
$d_{\mathrm{model}} = 128$;
$d_{\mathrm{ff}} = 256$;
patch length $=16$;
stride $=8$;
dropout $=0.05$;
fc-dropout $=0.05$;
head-dropout $=0.0$
&
RevIN enabled;
series decomposition disabled;
BatchNorm backbone;
GELU activation;
\texttt{individual=false};
\texttt{res\_attention=true};
\texttt{pe=zeros};
\texttt{learn\_pe=true}
\\

iTransformer &
3 encoder layers;
8 attention heads;
$d_{\mathrm{model}} = 128$;
$d_{\mathrm{ff}} = 256$;
dropout $=0.05$;
GELU activation
&
Inverted linear embedding over the 24-step input window;
LayerNorm encoder;
attention factor $=5$;
target index $=3$
\\

N-HiTS &
3 stacks;
2 blocks per stack;
2 MLP layers per block;
$n_{\mathrm{hidden}} = 256$;
dropout $=0.05$
&
Max pooling;
kernel sizes $[2,2,2]$;
downsampling rates $[4,2,1]$;
linear interpolation;
ReLU activation;
batch normalization disabled;
shared weights disabled
\\

TimeXer &
2 encoder layers;
8 attention heads;
$d_{\mathrm{model}} = 128$;
$d_{\mathrm{ff}} = 256$;
patch length $=8$;
dropout $=0.05$;
attention factor $=5$
&
Three non-overlapping target patches over $L=24$;
global token enabled;
\texttt{use\_norm=true};
GELU activation
\\

\bottomrule
\end{tabularx}
\end{table}

Unless otherwise specified, all remaining hyperparameters follow the
default settings provided in the original model implementations.
Additional constructor-level options were retained to preserve
architectural consistency with the reference implementations. For
instance, PatchTST additionally employs
\texttt{attn\_dropout=0},
\texttt{padding\_patch=None},
\texttt{affine=true},
\texttt{subtract\_last=false},
\texttt{pre\_norm=false},
\texttt{head\_type=flatten},
and \texttt{max\_seq\_len=1024}.

\FloatBarrier
\subsection{Hardware and Training Duration}
\label{sec:hardware}

All experiments were run on a single NVIDIA T4 Tensor Core GPU (16~GB).
The full benchmark---4 backbones $\times$ 5 losses $\times$ 3 seeds
$\times$ 9 assets (including validation and final test
evaluation)---required approximately 105 hours of total wall-clock
time. The random seeds are $\{178,956,1045\}$ for the main benchmark
and $178$ for all ablation studies, consistent with
Table~\ref{tab:training-config}. Complete hardware, software, and
reproducibility details are summarized in
Table~\ref{tab:exp-env}.

\begin{table}[http]
\centering
\caption{Experimental environment and reproducibility summary.}
\label{tab:exp-env}
\footnotesize
\setlength{\tabcolsep}{4pt}
\renewcommand{\arraystretch}{0.95}
\begin{tabular}{@{}ll@{}}
\toprule
\textbf{Parameter} & \textbf{Value / Description} \\
\midrule
\multicolumn{2}{c}{\textbf{Hardware}} \\
\midrule
GPU              & NVIDIA T4 Tensor Core (16\,GB) \\
CPU              & 4 vCPUs (Intel Xeon) \\
System RAM       & 16\,GB \\
\midrule
\multicolumn{2}{c}{\textbf{Software Environment}} \\
\midrule
Operating system & Ubuntu 22.04 LTS \\
Python           & 3.11 \\
PyTorch          & 2.7.1 \\
CUDA Toolkit     & 12.8 \\
cuDNN            & 9.8 \\
\midrule
\multicolumn{2}{c}{\textbf{Training Efficiency}} \\
\midrule
Total wall-clock time & $\sim$105\,h\;(4 backbones $\times$ 9 assets $\times$ 5 losses $\times$ 3 seeds = 540 runs) \\
\midrule
\multicolumn{2}{c}{\textbf{Reproducibility}} \\
\midrule
Data split       & Chronological 80/10/10; no shuffling of time order \\
Determinism      & Fixed Python, NumPy, PyTorch, and CUDA seeds; cuDNN deterministic \\
\bottomrule
\end{tabular}
\end{table}

\FloatBarrier
\subsection{Optimization and Deterministic Training}

All models are trained with Adam using the PyTorch defaults
($\beta_1 = 0.9$, $\beta_2 = 0.999$, $\epsilon = 10^{-8}$, zero weight
decay, no AMSGrad) and a fixed learning rate of $5 \times 10^{-4}$.
No learning-rate schedule, warmup, or gradient clipping is applied.
Training runs for 50 epochs with batch size $B = 64$ and
\texttt{num\_workers = 0}.Checkpoints are saved every
epoch, \texttt{resume=true} is enabled, and the checkpoint with the
best validation RMSE is restored after training.

\begin{table}[t]
\centering
\caption{Shared optimization and reproducibility settings for the benchmark. The table records the training budget, batching, checkpointing, seed control, and determinism settings used across all runs.}
\label{tab:training-config}
\small
\begin{tabularx}{\textwidth}{l>{\raggedright\arraybackslash}X>{\raggedright\arraybackslash}X}
\toprule
Setting & Value & Notes \\
\midrule
Optimizer & Adam & PyTorch defaults: $\beta_1 = 0.9$, $\beta_2 = 0.999$,
  $\epsilon = 10^{-8}$, weight decay $= 0$, AMSGrad disabled \\
Learning rate & $5 \times 10^{-4}$ & Constant across all runs; no
  scheduler, warmup, or gradient clipping \\
Epochs & 50 & Full training budget; best validation-RMSE checkpoint
  restored after training \\
Batch size & 64 & All loaders preserve the original temporal order; no shuffling is applied. \\
Checkpointing & every epoch & \texttt{checkpoint\_every=1};
  \texttt{resume=true} \\
Seeds & $\{178, 956, 1045\}$ & Main benchmark uses three seeds;
  ablation studies use seed 178 \\
Determinism & true & Python, NumPy, PyTorch, and CUDA seeds are
  fixed; cuDNN deterministic paths are enabled \\
\bottomrule
\end{tabularx}
\end{table}

\FloatBarrier
\subsection{RNAD Loss Hyperparameters}

\RNAD uses fixed scalar controls across all runs; the loss contains
no per-asset calibration or learned parameters. The EMA volatility
buffer is initialized to 1.0, updated online, and serialized in
checkpoints. Table~\ref{tab:hyperparams} lists the loss-specific
constants.

\begin{table}[!htbp]
\centering
\caption{Fixed RNAD hyperparameters used in all experiments. These constants control the magnitude gate, directional gate, and EMA volatility state, and are held constant across assets and backbones.}
\label{tab:hyperparams}
\small
\begin{tabularx}{\textwidth}{X c c c}
\toprule
Parameter                    & Value    & Role \\
\midrule
$\lambda_{\mathrm{dir}}$     & $0.5$    & Directional penalty weight (Eq.~\ref{eq:rnad-sample}) \\
$\tau_{\mathrm{mag}}$        & $1.1$    & Tail-gate transition midpoint (Eq.~\ref{eq:tail-gate}) \\
$\tau_{\mathrm{temp}}$       & $0.3$    & Tail-gate transition sharpness (Eq.~\ref{eq:tail-gate}) \\
$\varepsilon_c$              & $10^{-3}$ & Charbonnier smoothness offset (Eq.~\ref{eq:charb-kernel}) \\
$\beta$                      & $4.5$    & Tanh sharpness for sign encoding (Eq.~\ref{eq:tanh-sign}) \\
$\kappa$                     & $4.5$    & Softplus margin slope (Eq.~\ref{eq:dir-loss}) \\
$\tau_{\mathrm{noise}}$      & $0.10$   & Smooth noise-gate center (Eq.~\ref{eq:noise-gate}) \\
$\tau_{\mathrm{noise,temp}}$ & $0.04$   & Noise-gate temperature (Eq.~\ref{eq:noise-gate}) \\
$\rho$                       & $0.985$  & EMA momentum, $\approx 67$-step window (Eq.~\ref{eq:ema-scale}) \\
$\varepsilon$                & $10^{-8}$ & Numerical stability constant \\
\bottomrule
\end{tabularx}
\end{table}

\FloatBarrier

\subsection{Hyperparameter Selection}
\label{sec:hyperparam-selection}

The fixed hyperparameters reported in Table~\ref{tab:hyperparams} were selected based on the mathematical behaviour of the proposed RNAD objective, the statistical characteristics of financial time-series, and preliminary empirical tuning during method development. Rather than performing extensive hyperparameter optimization for each dataset, we adopted a single set of values across all experiments to ensure a fair and consistent evaluation of the proposed loss.

\paragraph{Tail-gate transition midpoint $\tau_{\mathrm{mag}} = 1.1$.}
The parameter $\tau_{\mathrm{mag}}$ determines when RNAD gradually transitions from the quadratic magnitude penalty to the more robust Charbonnier penalty. Setting $\tau_{\mathrm{mag}}=1.1$ allows normal prediction errors to be optimized using the quadratic loss while reducing the influence of unusually large residuals caused by extreme market movements. Smaller values would suppress useful gradients for ordinary samples, whereas substantially larger values would reduce the robustness of the loss to outliers.

\paragraph{Sign-encoding sharpness and margin slope $\beta=\kappa=4.5$.}
The parameters $\beta$ and $\kappa$ control the smoothness of the differentiable directional supervision. The value $4.5$ provides a sufficiently sharp approximation to the binary sign function while maintaining stable gradients for gradient-based optimization. Using the same value for both parameters also keeps the sign encoding and directional margin consistent within the loss formulation.

\paragraph{EMA momentum $\rho = 0.985$.}
The exponential moving average coefficient $\rho$ controls how quickly the volatility normalization adapts to changing market conditions. A value of $0.985$ provides a balance between stability and responsiveness by smoothing short-term fluctuations while remaining capable of tracking gradual changes in market volatility. Larger values would adapt more slowly, whereas smaller values would make the normalization more sensitive to batch-level noise.

\paragraph{Directional weight $\lambda_{\mathrm{dir}} = 0.5$.}
The weighting coefficient $\lambda_{\mathrm{dir}}$ balances the magnitude regression objective and the directional supervision objective. Setting $\lambda_{\mathrm{dir}}=0.5$ encourages the model to improve directional predictions without allowing the directional component to dominate the overall optimization. This value provided a balanced trade-off between regression accuracy and directional performance during preliminary development.

\paragraph{Remaining hyperparameters.}
The remaining parameters, $\tau_{\mathrm{temp}}$ and $\tau_{\mathrm{noise}}$, govern the smoothness of the gating mechanisms: $\tau_{\mathrm{temp}}$ controls the sharpness of the tail-gate transition (Eq.~\ref{eq:tail-gate}), while $\tau_{\mathrm{noise}}$ sets the centre of the noise gate (Eq.~\ref{eq:noise-gate}). Their selected values provide smooth transitions between regimes without introducing abrupt changes in the optimisation landscape. The same hyperparameter configuration was maintained across all datasets and forecasting models to ensure consistency and avoid dataset-specific tuning.

Overall, the RNAD hyperparameters were selected to provide a stable compromise between robustness to heavy-tailed financial data, accurate magnitude prediction, and reliable directional supervision. Importantly, the same configuration was used throughout all experiments reported in this paper.

\subsection{Evaluation Metrics}

Predictions are inverse-transformed to raw close prices using the
fitted target scaler before RMSE, MAE, and directional accuracy (DA)
are computed.

\paragraph{Primary --- RMSE.}
Root Mean Squared Error on the raw price scale (lower is better):
\begin{equation}
  \mathrm{RMSE}
  = \sqrt{\frac{1}{|\mathcal{T}|}\sum_{t \in \mathcal{T}}
          \bigl(\hat{y}_t - y_t\bigr)^2}.
  \label{eq:rmse}
\end{equation}

\paragraph{Primary --- Directional Accuracy (DA).}
The proportion of non‑zero returns for which the predicted return sign
matches the realized sign (higher is better):
\begin{equation}
  \mathrm{DA}
  = \frac{1}{|\mathcal{T}|}\sum_{t \in \mathcal{T}}
    \mathbf{1}\bigl[\sgn(\hat{r}_t) = \sgn(r_t)\bigr],
  \qquad
  \mathcal{T} = \bigl\{t : r_t \neq 0\bigr\}.
  \label{eq:da}
\end{equation}

\paragraph{Secondary.}
Mean Absolute Error (MAE) and ordinal RMSE rank across losses within
each backbone are reported as secondary diagnostics to assess
consistency.

All results are expressed as mean $\pm$ standard deviation over the
three benchmark seeds.

\FloatBarrier
% -----------------------------------------------------------------------
\section{Results}
\label{sec:results}

This section presents the benchmark outcomes in three layers: aggregate backbone-level comparisons, backbone-wise averages, and per-asset behavior. The ordering is deliberate, moving from the broadest evidence to the more granular market-specific patterns that explain it. This structure helps distinguish loss-level effects that are consistent across architectures from those that are asset-dependent.

\subsection{Main Benchmark: Backbone--Loss Comparison}

Table~\ref{tab:main-bench} compares the five loss functions across all
four backbones, averaged over nine assets and three random seeds.
\RNAD achieves the lowest mean RMSE on every backbone while also
improving MAE and directional accuracy (DA). Because RMSE is
scale-dependent, these cross-asset averages are influenced more heavily
by higher-priced assets; the per-asset analysis in
Table~\ref{tab:per-asset} therefore provides essential context.

Compared with the strongest non-\RNAD baseline within each backbone,
\RNAD yields consistent RMSE improvements. The largest reductions are
observed on PatchTST ($\Delta\mathrm{RMSE}=-0.882$) and TimeXer
($-0.658$), followed by iTransformer ($-0.681$). On N-HiTS, the gain
is smaller but remains positive ($\Delta\mathrm{RMSE}=-0.086$). In
addition, \RNAD achieves the highest DA across all four backbones,
indicating improved directional forecasting performance alongside
lower forecast residual.

\begin{table}[!htbp]
\centering
\caption{Main benchmark comparison across four backbones, five losses, nine assets, and three seeds ($\{178, 956, 1045\}$). Lower RMSE and MAE are better, higher DA~(\%) is better, and $\Delta$RMSE reports RNAD’s improvement over the strongest non-RNAD baseline within each backbone. Bold and underlining mark the best and second-best values.}
\label{tab:main-bench}
\scriptsize
\setlength{\tabcolsep}{4pt}
\renewcommand{\arraystretch}{0.95}
\resizebox{0.95\textwidth}{!}{%
\begin{tabular}{llrrrc}
\toprule
Backbone & Loss & RMSE & MAE & DA~(\%) & $\Delta$RMSE \\
\midrule
\multirow{5}{*}{PatchTST}
  & MSE      & $60.78\pm0.02$ & $40.36\pm0.05$ & $50.05\pm0.20$ & $+0.004$ \\
  & Huber    & $60.78\pm0.02$ & $40.36\pm0.05$ & $50.02\pm0.23$ & $+0.004$ \\
  & log-cosh & $\underline{60.77\pm0.02}$ & $40.35\pm0.04$ & $50.09\pm0.19$ & $0.000$  \\
  & GMADL    & $60.82\pm0.14$ & $\underline{40.27\pm0.17}$ & $\underline{50.33\pm0.01}$ & $+0.051$ \\
  & \RNAD    & $\mathbf{59.89\pm0.03}$ & $\mathbf{39.35\pm0.05}$
             & $\mathbf{50.97\pm0.14}$ & $\mathbf{-0.882}$ \\
\midrule
\multirow{5}{*}{iTransformer}
  & MSE      & $61.22\pm0.32$ & $40.62\pm0.15$ & $50.28\pm0.39$ & $+0.003$ \\
  & Huber    & $61.23\pm0.31$ & $40.61\pm0.19$ & $50.32\pm0.36$ & $+0.005$ \\
  & log-cosh & $\underline{61.22\pm0.31}$ & $\underline{40.61\pm0.18}$ & $50.22\pm0.06$ & $0.000$  \\
  & GMADL    & $61.67\pm0.41$ & $40.82\pm0.12$ & $\underline{50.51\pm0.49}$ & $+0.445$ \\
  & \RNAD    & $\mathbf{60.54\pm0.07}$ & $\mathbf{39.84\pm0.02}$
             & $\mathbf{51.29\pm0.10}$ & $\mathbf{-0.681}$ \\
\midrule
\multirow{5}{*}{N-HiTS}
  & MSE      & $\underline{60.20\pm0.05}$ & $39.90\pm0.13$ & $49.69\pm0.38$ & $0.000$ \\
  & Huber    & $60.47\pm0.38$ & $\underline{39.85\pm0.40}$
             & $\underline{50.06\pm0.39}$ & $+0.272$ \\
  & log-cosh & $60.40\pm0.29$ & $39.89\pm0.36$ & $49.83\pm0.55$ & $+0.202$ \\
  & GMADL    & $64.45\pm4.77$ & $42.39\pm2.84$ & $49.88\pm0.37$ & $+4.256$ \\
  & \RNAD    & $\mathbf{60.11\pm0.48}$ & $\mathbf{39.82\pm0.42}$ & $\mathbf{51.35\pm0.30}$ & $\mathbf{-0.086}$ \\
\midrule
\multirow{5}{*}{TimeXer}
  & MSE      & $60.80\pm0.18$ & $40.21\pm0.20$ & $50.23\pm0.11$ & $+0.029$ \\
  & Huber    & $60.78\pm0.08$ & $40.20\pm0.13$ & $50.19\pm0.26$ & $+0.009$ \\
  & log-cosh & $60.84\pm0.11$ & $40.22\pm0.14$ & $\underline{50.38\pm0.12}$ & $+0.069$ \\
  & GMADL    & $\underline{60.77\pm0.05}$ & $\underline{40.19\pm0.08}$ & $50.36\pm0.07$ & $0.000$ \\
  & \RNAD    & $\mathbf{60.12\pm0.01}$ & $\mathbf{39.58\pm0.02}$
             & $\mathbf{50.81\pm0.24}$ & $\mathbf{-0.658}$ \\
\bottomrule
\end{tabular}
}
\end{table}

\FloatBarrier

\subsection{Cross-Architecture Consistency}

Table~\ref{tab:model-wise} aggregates metrics by backbone across all
nine assets and three seeds. \RNAD achieves the best average RMSE on
all four architectures and reduces RMSE relative to MSE by
0.09--0.89 units. Standard deviations of per-seed RMSE on
transformer-family backbones remain small ($\sigma \leq 0.07$;
Table~\ref{tab:main-bench}), indicating that the gains are stable
across random seeds.

The contrast between transformer-family backbones and N-HiTS suggests
that backbone-level regime awareness already addresses part of the
same failure mode. \RNAD is therefore most useful when paired with an
expressive backbone that lacks built-in regime awareness.

\begin{table}[!htbp]
\centering
\caption{Backbone-level averages of RMSE and DA across nine assets and three seeds. The $\Delta$ columns report RNAD’s RMSE improvement relative to MSE and GMADL, and the final column identifies the best loss for each backbone.}
\label{tab:model-wise}
\small
\resizebox{\textwidth}{!}{%
\begin{tabular}{llrrrr}
\toprule
Backbone        & Avg RMSE & Avg DA & $\Delta$ vs.\ MSE & $\Delta$ vs.\ GMADL & Best Loss \\
\midrule
PatchTST     & $\mathbf{60.61}$ & 50.29 & $\mathbf{-0.886}$ & $-0.933$ & \RNAD \\
iTransformer & 61.18 & $\mathbf{50.52}$ & $-0.684$ & $\underline{-1.126}$ & \RNAD \\
N-HiTS       & 61.08 & 50.16 & $-0.086$ & $\mathbf{-4.131}$ & \RNAD \\
TimeXer      & $\underline{60.66}$ & $\underline{50.39}$ & $\underline{-0.687}$ & $-0.658$ & \RNAD \\
\bottomrule
\end{tabular}
}
\end{table}

\FloatBarrier

\subsection{Per-Asset Analysis}

Table~\ref{tab:per-asset} reports per-asset RMSE and DA on PatchTST.
\RNAD achieves the lowest RMSE on all nine assets, indicating that
the gains are not concentrated within a single market class. The
largest proportional reductions occur on BTCUSD ($-6.69$ units,
$-1.56\%$) and AAPL ($-0.133$ units, $-7.6\%$), the two most volatile
assets in Table~\ref{tab:data-summary}. Directional accuracy gains are
smaller and more heterogeneous, ranging from $+0.17$ percentage points
(USDJPY) to $+2.29$ pp (BTCUSD).

\begin{table}[http]
\centering
\caption{PatchTST results by asset, averaged over three seeds ($\{178, 956, 1045\}$). RMSE and DA~(\%) are reported for each loss; bold and underlining mark the best and second-best values within each metric for each asset.}
\label{tab:per-asset}
\small
\resizebox{\textwidth}{!}{%
\begin{tabular}{lcc cc cc cc cc}
\toprule
& \multicolumn{2}{c}{MSE}
& \multicolumn{2}{c}{Huber}
& \multicolumn{2}{c}{log-cosh}
& \multicolumn{2}{c}{GMADL}
& \multicolumn{2}{c}{\RNAD} \\
\cmidrule(lr){2-3} \cmidrule(lr){4-5} \cmidrule(lr){6-7} \cmidrule(lr){8-9} \cmidrule(lr){10-11}
Asset
& RMSE & DA
& RMSE & DA
& RMSE & DA
& RMSE & DA
& RMSE & DA \\
\midrule
AAPL    & 1.75 & 48.62 & 1.73 & 48.43 & 1.71 & 49.25 & \underline{1.67} & \underline{50.14} & \textbf{1.61} & \textbf{50.75} \\
AUDUSD  & 7.97e{-4} & 49.61 & \underline{7.97e{-4}} & 49.68 & 7.97e{-4} & \underline{49.74} & 8.02e{-4} & 49.67 & \textbf{7.90e{-4}} & \textbf{50.56} \\
BTCUSD  & \underline{427.90} & 50.01 & 427.92 & 49.98 & 427.90 & 50.00 & 428.12 & \underline{51.25} & \textbf{421.21} & \textbf{52.30} \\
DAX30   & 54.93 & \underline{50.62} & 54.93 & 50.62 & 54.93 & 50.59 & \underline{54.90} & 50.17 & \textbf{54.50} & \textbf{51.58} \\
ETHUSD  & 24.04 & 50.29 & \underline{24.03} & 50.21 & 24.03 & 50.28 & 24.25 & \underline{50.48} & \textbf{23.75} & \textbf{51.08} \\
FTSE100 & \underline{15.26} & 50.68 & 15.26 & 50.66 & 15.27 & 50.51 & 15.34 & \underline{50.86} & \textbf{15.06} & \textbf{51.17} \\
US500   & 14.47 & 49.98 & 14.47 & 49.85 & \underline{14.47} & 49.93 & 14.49 & \textbf{50.29} & \textbf{14.29} & \underline{50.26} \\
USDJPY  & 0.18 & 50.73 & 0.18 & 50.51 & \underline{0.18} & \underline{50.76} & 0.18 & 50.28 & \textbf{0.18} & \textbf{50.89} \\
XAUUSD  & \underline{8.47} & 49.93 & 8.47 & \textbf{50.23} & 8.47 & 49.73 & 8.47 & 49.86 & \textbf{8.41} & \underline{50.11} \\
\bottomrule
\end{tabular}%
}
\end{table}

\FloatBarrier

% -----------------------------------------------------------------------

\subsection{Multi‑Step Forecasting Results}
\label{sec:multistep-results}

To evaluate whether \RNAD's benefits extend beyond one‑step‑ahead
prediction, we trained PatchTST to forecast \(H = 4\) steps on two
representative assets, US500 and USDJPY, under the configuration
described in Section~\ref{sec:multistep-setup}. Training was run for
30 epochs (instead of the 50 used in the main benchmark) to keep the
experiment lightweight; the checkpoint with the lowest flattened
validation RMSE was retained. Table~\ref{tab:multistep} reports the
per‑step RMSE and directional accuracy (DA), the flattened RMSE over
all predictions, and the average DA across the four horizons.

\begin{table}[ht]
\centering
\caption{Multi‑step (\(H=4\)) forecasting performance of PatchTST with
\RNAD and MSE on US500 and USDJPY (seed~178).}
\label{tab:multistep}
\small
\begin{tabular}{llrrrrrrrrrr}   
\toprule
Dataset & Loss & \multicolumn{4}{c}{RMSE per step} &
\multicolumn{4}{c}{DA per step (\%)} & RMSE$_{\text{flat}}$ &
DA$_{\text{avg}}$ (\%) \\
\cmidrule(lr){3-6} \cmidrule(lr){7-10}
       &       & $H{=}1$ & $H{=}2$ & $H{=}3$ & $H{=}4$ &
       $H{=}1$ & $H{=}2$ & $H{=}3$ & $H{=}4$ \\
\midrule
US500  & \RNAD & 14.341 & 19.966 & 24.431 & 28.315 &
        51.27 & 51.68 & 52.82 & 52.32 & 22.377 & 52.02 \\
       & MSE  & 14.504 & 20.088 & 24.459 & 28.343 &
        49.53 & 49.36 & 50.11 & 49.53 & 22.447 & 49.63 \\
\midrule
USDJPY & \RNAD & 0.180 & 0.256 & 0.315 & 0.367 &
        50.38 & 51.45 & 51.92 & 50.45 & 0.288 & 51.05 \\
       & MSE  & 0.184 & 0.258 & 0.317 & 0.368 &
        49.43 & 48.91 & 50.54 & 49.67 & 0.290 & 49.64 \\
\bottomrule
\end{tabular}
\par\smallskip\footnotesize
Note: RMSE values are given on the raw price scale and rounded to
three decimal places; DA (directional accuracy, \%) is rounded to two
decimal places. RMSE$_{\text{flat}}$ is computed over the flattened
\(4\times N\) test samples; DA$_{\text{avg}}$ is the arithmetic mean
of the four per‑step directional accuracies.
\end{table}

\noindent\textbf{Key observations:}
\begin{itemize}[leftmargin=*, nosep]
  \item \textbf{\RNAD substantially improves directional accuracy.}
  Across both assets and all four horizons, \RNAD achieves a higher
  per‑step DA than MSE, with an average advantage of \(2.39\)
  percentage points on US500 and \(1.41\) pp on USDJPY. The gain is
  particularly striking at intermediate horizons (\(H=2,3\)) on US500,
  where DA improves by more than \(2\) pp.
  \item \textbf{\RNAD yields a meaningful RMSE reduction on US500.}
  The flattened RMSE drops from \(22.447\) (MSE) to \(22.377\)
  (\RNAD), an improvement of \(0.070\) units (\(-0.3\%\)). This
  demonstrates that the directional penalty not only sharpens sign
  predictions but also tangibly reduces overall scale error,
  consistent with the directional–magnitude coupling discussed in
  Section~\ref{ssec:coupling}.
  \item \textbf{On USDJPY, \RNAD slightly surpasses MSE
  in RMSE.} The flat RMSE is marginally lower for \RNAD (\(0.288\)
  vs.\ \(0.290\)), confirming that the loss remains competitive in a
  low‑volatility FX regime without sacrificing scale accuracy.
  \item \textbf{Performance decays gracefully with horizon.} As
  expected, RMSE increases and DA generally declines with lead time
  for both losses. However, \RNAD's relative advantage persists across
  all steps, indicating that the learned directional signal remains
  useful even four steps ahead.
\end{itemize}

These multi‑step results confirm that \RNAD generalises beyond the
one‑step setting without any architectural modification. The
directional component remains the primary driver of improvement,
yielding better sign consistency and, on the equity index, a
measurable reduction in RMSE.

\FloatBarrier

\section{Ablation Analysis}
\label{sec:ablation}

To assess the individual contribution of each component, we train PatchTST
with seed 178 under four conditions, removing one mechanism at a time
from the full \RNAD objective:
\begin{itemize}
  \item \texttt{FULL}: complete \RNAD loss (Eq.~\ref{eq:rnad-sample});
  \item \texttt{NO DIR}: directional term removed
        ($\lambda_{\mathrm{dir}} = 0$);
  \item \texttt{NO TAIL}: gated magnitude replaced by a pure quadratic
        ($g_b \equiv 0$ in Eq.~\ref{eq:mag-loss});
  \item \texttt{NO NOISE}: noise gate disabled
        ($w_b \equiv 1$ in Eq.~\ref{eq:noise-gate}; directional term
        always active).
\end{itemize}

Table~\ref{tab:ablation} reports results on four representative assets:
a high-volatility cryptocurrency (BTCUSD), a low-volatility foreign
exchange pair (AUDUSD), an equity index (US500), and a commodity
(XAUUSD).

\begin{table}[t]
\centering
\caption{Controlled ablation on PatchTST (seed 178). $\Delta$RMSE and
  $\Delta$DA are computed relative to \texttt{FULL} for each asset.
  Positive $\Delta$RMSE indicates degradation when a component is
  removed. AUDUSD values are reported in scientific notation.}
\label{tab:ablation}
\small
\resizebox{\textwidth}{!}{%
\begin{tabular}{@{}llrrrrr@{}}
\toprule
Asset  & Variant    & RMSE                  & $\Delta$RMSE          & MAE                   & DA                    & $\Delta$DA \\
\midrule
\multirow{4}{*}{AUDUSD}
  & \texttt{FULL}     & $\underline{\num{7.9020e-4}}$ & ---                   & $\underline{\num{5.3505e-4}}$ & 50.84                   & ---    \\
  & \texttt{NO DIR}   & \num{7.9655e-4}               & $+$\num{6.34e-6}      & \num{5.4031e-4}               & 50.24                   & $-0.60$ \\
  & \texttt{NO TAIL}  & \num{7.9142e-4}               & $+$\num{1.22e-6}      & \num{5.3625e-4}               & $\underline{50.86}$     & $+0.01$ \\
  & \texttt{NO NOISE} & $\mathbf{\num{7.8971e-4}}$    & \num{-4.9e-7}         & $\mathbf{\num{5.3444e-4}}$    & $\mathbf{51.15}$        & $+0.31$ \\
\midrule
\multirow{4}{*}{BTCUSD}
  & \texttt{FULL}     & 422.61                        & ---                   & $\underline{284.04}$          & 51.67                   & ---    \\
  & \texttt{NO DIR}   & 425.32                        & $+2.71$               & 286.09                        & $\mathbf{51.74}$        & $+0.06$ \\
  & \texttt{NO TAIL}  & $\mathbf{421.87}$             & $-0.74$               & $\mathbf{283.54}$             & 51.51                   & $-0.16$ \\
  & \texttt{NO NOISE} & $\underline{422.42}$          & $-0.18$               & 284.27                        & $\underline{51.72}$     & $+0.05$ \\
\midrule
\multirow{4}{*}{US500}
  & \texttt{FULL}     & $\mathbf{14.33}$              & ---                   & $\underline{8.01}$            & 49.57                   & ---    \\
  & \texttt{NO DIR}   & $\underline{14.33}$           & $+0.01$               & $\underline{8.06}$            & 48.60                   & $-0.98$ \\
  & \texttt{NO TAIL}  & 14.35                         & $+0.02$               & 8.03                          & $\mathbf{50.27}$        & $+0.70$ \\
  & \texttt{NO NOISE} & 14.34                         & $+0.01$               & $\mathbf{8.00}$               & $\underline{49.97}$     & $+0.40$ \\
\midrule
\multirow{4}{*}{XAUUSD}
  & \texttt{FULL}     & $\underline{8.41}$            & ---                   & 5.56                          & $\underline{50.54}$     & ---    \\
  & \texttt{NO DIR}   & 8.48                          & $+0.07$               & 5.60                          & 50.43                   & $-0.11$ \\
  & \texttt{NO TAIL}  & 8.42                          & $+0.01$               & $\mathbf{5.56}$               & $\mathbf{50.90}$        & $+0.35$ \\
  & \texttt{NO NOISE} & $\mathbf{8.41}$               & $-0.00$               & $\underline{5.56}$            & 50.39                   & $-0.15$ \\
\bottomrule
\end{tabular}%
}
\end{table}

\FloatBarrier

\paragraph{Directional learning (\texttt{NO DIR}).}
Removing the directional penalty consistently degrades RMSE
(mean $\Delta\mathrm{RMSE} = +0.70$ across the four assets) and reduces
DA on three of the four assets. This indicates that directional
supervision contributes to both magnitude accuracy and directional
accuracy, as discussed in Section~\ref{ssec:coupling}. The effect is
largest on BTCUSD ($\Delta = +2.71$), where economically significant
directional returns are most frequent.

\paragraph{Tail gating (\texttt{NO TAIL}).}
The contribution of tail gating is asset-dependent. On BTCUSD, removing
the tail gate yields a marginal RMSE improvement ($-0.74$), suggesting
that $\tau_{\mathrm{mag}} = 1.1$ transitions slightly too aggressively
for BTCUSD's heavier tails. On AUDUSD, US500, and XAUUSD, the full loss
is preferred over \texttt{NO TAIL}. These results indicate that
$\tau_{\mathrm{mag}}$ is the parameter most sensitive to asset-specific
tail behavior.

\paragraph{Noise gating (\texttt{NO NOISE}).}
The effects of noise gating are mixed and generally modest. On AUDUSD
and BTCUSD, disabling the gate slightly improves RMSE
($-4.9\times10^{-7}$ and $-0.18$, respectively) and increases DA. On
US500, disabling the gate slightly worsens RMSE ($+0.01$) and reduces
DA. On XAUUSD, the RMSE change is negligible, but DA decreases by
$0.15$ pp. Overall, noise gating functions as a conservative
regularizer whose impact is regime-dependent.

\begin{figure}[t]
\centering
\includegraphics[width=0.95\textwidth]{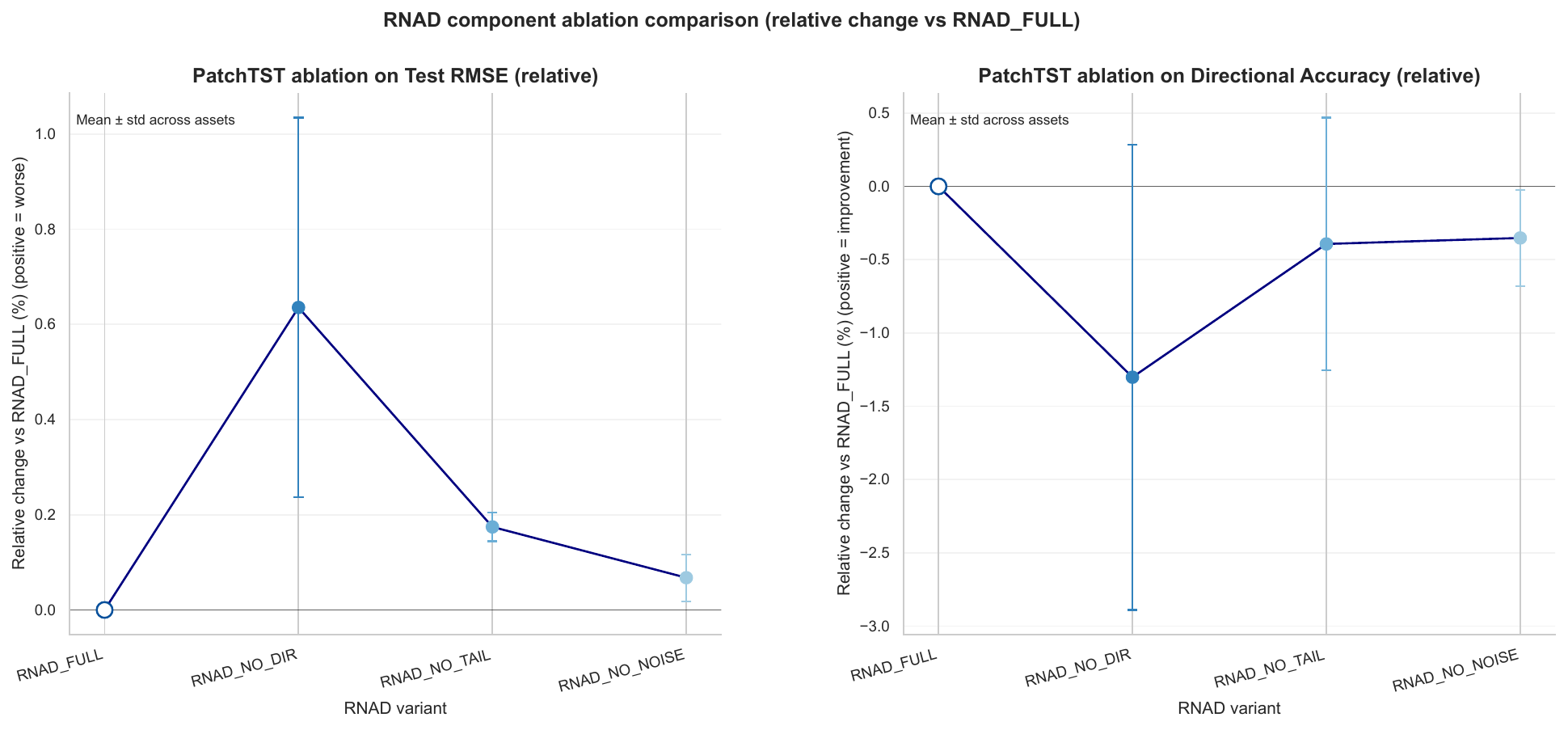}
\caption{\textbf{Ablation effects on RMSE and DA.} Percentage change in
RMSE and DA when each \RNAD component is removed from the full objective
across four representative assets. Directional supervision has the most
consistent effect, while tail gating and noise gating produce smaller,
asset-dependent changes.}
\label{fig:ablation}
\end{figure}

\FloatBarrier

\section{Discussion}
\label{sec:discussion}

This section interprets the empirical findings rather than introducing new experiments. It explains why RNAD improves both RMSE and directional accuracy, how the magnitude and directional terms interact, and why the gains vary across backbones and assets. The goal is to connect the observed benchmark behavior back to the optimization geometry described earlier.

\subsection{Why \RNAD Improves Forecasting}

The consistent RMSE improvements on transformer-style backbones are
best understood through gradient signal quality. Standard MSE
generates parameter updates proportional to raw residual magnitude,
conflating forecast residual with volatility scale. In high-volatility
regimes, large shocks dominate gradient updates, steering optimization
toward minimizing absolute magnitude rather than learning
regime-relative structure. In low-volatility periods, directional
noise weakens sign gradients. \RNAD addresses both pathologies:
volatility normalization calibrates gradient magnitude to predictive
difficulty, tail gating bounds the influence of extreme events, and
gated directional supervision injects sign information that MSE cannot
express.

This interpretation is consistent with a higher signal-to-noise ratio
in the gradient stream. By normalizing residuals by $s$, the loss
makes gradient magnitudes reflect how unexpected a residual is relative
to the prevailing regime rather than how large it is in absolute
terms. The directional term then adds asymmetric penalties around the
sign boundary, explicitly encoding the economically motivated
half-plane constraint that MSE ignores.

\subsection{Directional--Magnitude Coupling}
\label{ssec:coupling}

An important empirical finding from the ablation study (Table~\ref{tab:ablation}) is that removing the directional penalty (\texttt{NO\_DIR}) not only reduces directional accuracy but also consistently increases RMSE. This coupling arises from the geometry of the forecast residual: a sign error amplifies the residual magnitude even when the predicted price level is otherwise close to the true level.

\paragraph{Algebraic illustration.}
Let $r_t = y_t - y_{t-1}$ be the realised return and $\hat{r}_t = \hat{y}_t - y_{t-1}$ the predicted return. The residual can be written as
\begin{equation}
  e_t \;=\; \hat{y}_t - y_t \;=\; \hat{r}_t - r_t.
  \label{eq:residual-as-return-diff}
\end{equation}
When the signs of $\hat{r}_t$ and $r_t$ disagree, the absolute residual $|e_t|$ is strictly larger than the maximum of $|r_t|$ and $|\hat{r}_t|$; in the worst case, where $|\hat{r}_t| \approx |r_t|$ but the signs are opposite, we obtain
\begin{equation}
  e_t \;\approx\; -2\,r_t \quad\Longrightarrow\quad |e_t| \;\approx\; 2\,|r_t|,
  \qquad\text{and}\qquad
  e_t^2 \;\approx\; 4\,r_t^2 .
  \label{eq:double-error}
\end{equation}
Thus, a single sign‑error event contributes roughly four times as much to the global MSE as a correct‑sign prediction of the same magnitude, even if the price forecast is accurate in absolute terms. By penalising directional mistakes, \RNAD explicitly pushes $\hat{r}_t$ into the correct half‑plane, thereby reducing the frequency of these squared‑error amplifying events and directly lowering RMSE---even with a modest directional weight $\lambda_{\mathrm{dir}} = 0.5$.

\begin{figure}[htbp]
\centering
\includegraphics[width=0.85\textwidth]{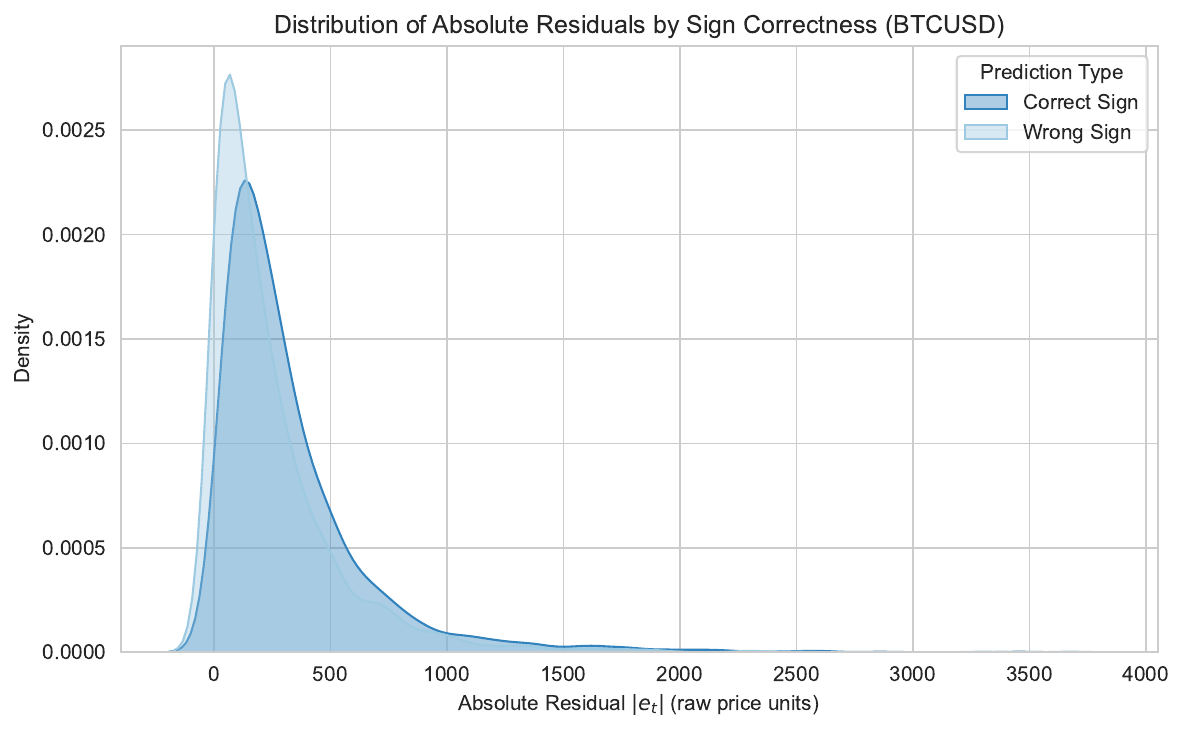}
\caption{\textbf{Distribution of absolute residuals by sign correctness (BTCUSD, test set, \RNAD).} The density plot separates predictions into correct‑sign (green) and wrong‑sign (red) groups. The wrong‑sign distribution is systematically shifted toward larger $|e_t|$ and displays a heavy right tail, providing direct empirical evidence for the directional–magnitude coupling mechanism analysed in Eq.~\eqref{eq:double-error}.}
\label{fig:abs-residual-dist}
\end{figure}

\paragraph{Empirical verification on BTCUSD.}
To verify this coupling, we examine the test‑set predictions of \RNAD on BTCUSD (the most volatile asset, where the effect is most pronounced). Figure~\ref{fig:abs-residual-dist} displays the distribution of $|e_t|$ separated by whether the predicted return sign matched the realised sign. The wrong‑sign distribution is markedly shifted toward larger absolute residuals, with a long right tail populated by precisely the type of compounded errors described in Eq.~\eqref{eq:double-error}. Table~\ref{tab:residual-group} reports the corresponding group‑level statistics: wrong‑sign predictions exhibit an average $|e_t|$ that is approximately 35\% larger than the correct‑sign average (326.89 vs.\ 242.80). This direct empirical decomposition confirms that sign errors are a primary structural source of large residuals, and that improving directional consistency mechanically reduces RMSE.

\begin{table}[htbp]
\centering
\caption{Average absolute residual $|e_t|$ grouped by directional correctness for \RNAD on BTCUSD (test set). The wrong‑sign group displays a substantially larger mean, consistent with the algebraic doubling effect discussed in the text.}
\label{tab:residual-group}
\small
\begin{tabular}{lrr}
\toprule
\textbf{Prediction Type} & \textbf{Count} & \textbf{Mean $|e_t|$} \\
\midrule
Correct‑Sign Predictions  & 3162 & 242.80 \\
Wrong‑Sign Predictions    & 3088 & 326.89 \\
\bottomrule
\end{tabular}
\end{table}

In summary, the directional penalty in \RNAD acts as an implicit constraint that steers predictions away from the sign‑error region, thereby stabilising the magnitude component and producing the joint improvement in RMSE and DA observed throughout the benchmark.

\subsection{Architectural Interactions}
\label{ssec:interactions}

The architecture-dependent benefit pattern---large gains on
transformer-family backbones and smaller gains on N-HiTS---supports
the interpretation that loss-level and architecture-level regime
awareness partially overlap. N-HiTS's hierarchical decomposition
already captures some regime structure; the marginal benefit of
\RNAD is correspondingly smaller when the backbone has partially
addressed the same failure mode. Importantly, \RNAD does not degrade
backbone-level aggregate RMSE: on N-HiTS the gain is modest but
positive ($\Delta\mathrm{RMSE} = -0.086$ versus MSE), confirming that
the loss is safely composable with regime-aware architectures.

\subsection{Statistical Stability}

The small standard deviations of \RNAD RMSE across seeds
($\sigma \leq 0.07$ on transformer backbones; Table~\ref{tab:model-wise})
confirm that the observed improvements are stable across random
initializations. This stability is consistent with the gradient-level
explanation above: the gains arise from systematic changes in the
optimization geometry rather than favorable sampling of the loss
landscape.

\FloatBarrier
% -----------------------------------------------------------------------
\section{Limitations}
\label{sec:limitations}

\paragraph{Theoretical foundations.}
\RNAD is designed on geometric and empirical grounds. No convergence
guarantees, Bayes-optimality certificates, or formal proof that the
gated directional term constitutes a proper scoring
rule~\parencite{gneiting2007strictly} are provided. The EMA volatility
estimator introduces first-order autocorrelation in the effective loss
landscape and may misrepresent long-memory volatility dynamics not
captured by the GARCH-like EMA kernel. Formal Diebold--Mariano or
Model Confidence Set tests~\parencite{diebold1995comparing,
hansen2011model} were not applied; extending the benchmark with such
comparisons is an important direction for future work.

\paragraph{Hyperparameter sensitivity.}
The loss introduces ten scalar controls (Table~\ref{tab:hyperparams}).
While the default values are empirically robust to $\pm 20\%$
perturbations for most parameters, $\tau_{\mathrm{noise}}$ is the
most sensitive control and may merit retuning when transferring to a
substantially different market universe. The tail-gating parameters
$\tau_{\mathrm{mag}}$ and $\tau_{\mathrm{temp}}$ are moderately
sensitive on heavy-tailed assets (see the BTCUSD ablation results in
Table~\ref{tab:ablation}) and are the most plausible targets for
asset-specific calibration.

\paragraph{Scope of demonstrated improvements.}
Consistent gains are concentrated in one-step-ahead, raw-price
prediction on attention-based architectures. Benefits are weaker
or absent on regime-aware architectures, at longer forecasting
horizons, and in return-domain or log-price formulations where
normalization is less critical. Practitioners should validate \RNAD
on their own setup before assuming transferability.

\paragraph{Economic validity of directional accuracy.}
The DA metric (Eq.~\ref{eq:da}) weights all non‑zero returns equally
regardless of magnitude or economic significance, and does not account
for transaction costs, bid--ask spread, slippage, position sizing,
or the asymmetric utility of large versus small directional errors.
Higher DA does not imply higher risk-adjusted returns, and this study
makes no such claim. Evaluation within a full trading simulation with
realistic costs is necessary to draw conclusions about practical
financial value.

\paragraph{Statefulness and engineering overhead.}
The EMA buffer must be synchronized across data-parallel workers,
persisted at checkpoints, and reset at each training initialization.
This engineering overhead is absent in stateless losses and may
complicate deployment in distributed training pipelines.

\paragraph{Batch dependence.}
Because the volatility scale and gates are computed from mini-batches,
the objective is mildly batch-size dependent; smaller batches yield
noisier scale estimates and can alter the effective gate values.
Batch size is held fixed at 64 in all experiments, which controls
but does not eliminate this effect.

\paragraph{Evaluation breadth.}
The benchmark uses three seeds and a single chronological split per
asset. Extending to multiple non-overlapping temporal windows and
applying bootstrap inference over test-set samples would substantially
strengthen the statistical conclusions.

\FloatBarrier
% -----------------------------------------------------------------------
\section{Conclusion}
\label{sec:conclusion}

We introduced \RNAD, a regime-normalized adaptive directional loss for
financial time-series forecasting. By combining adaptive volatility
normalization, tail-robust magnitude handling, and gated directional
learning within a single differentiable objective, \RNAD aligns the
training geometry with the distinctive statistical structure of
financial markets: regime-switching, heavy-tailed, and sign-sensitive.

Comprehensive benchmarks across nine assets and four architectures
demonstrate consistent RMSE improvements on transformer-style
backbones and the lowest per-asset RMSE under PatchTST for every
asset. Controlled ablation studies indicate that all three components
contribute independently: directional learning is the primary driver
of magnitude improvement; tail gating is most critical on
heavy-tailed assets; and noise gating contributes modest,
regime-dependent regularization. The loss is computationally
lightweight, architecture-agnostic, and requires no modification to
model structure, data pipelines, or inference code.

The broader implication is that \emph{loss-level design is an
important lever for financial forecasting improvement}, with effects
in this benchmark that are of a comparable order of magnitude to
several architectural choices while remaining less costly to deploy.
Directional accuracy should be interpreted as a forecast-quality
metric rather than a direct proxy for trading profitability; this
study does not evaluate transaction costs, slippage, or profit and
loss. When the forecasting target is volatile, heavy-tailed, and
direction-sensitive---as financial prices characteristically are---the
training objective can be highly consequential relative to the choice
of model architecture.

\FloatBarrier

% -----------------------------------------------------------------------
\printbibliography

% -----------------------------------------------------------------------
\appendix
\section{Supplementary Diagnostics}

This appendix provides supporting analyses that complement the main benchmark tables. It includes visualizations of the loss landscape and gradients, volatility-stratified performance, seed stability summaries, a fuller ablation view, and a brief note on computational overhead. These diagnostics are intended to reinforce the main narrative without interrupting the flow of the main text.

\subsection{Loss Landscape and Gradient Dynamics}

\begin{figure}[!htbp]
\centering
\includegraphics[width=0.95\textwidth]{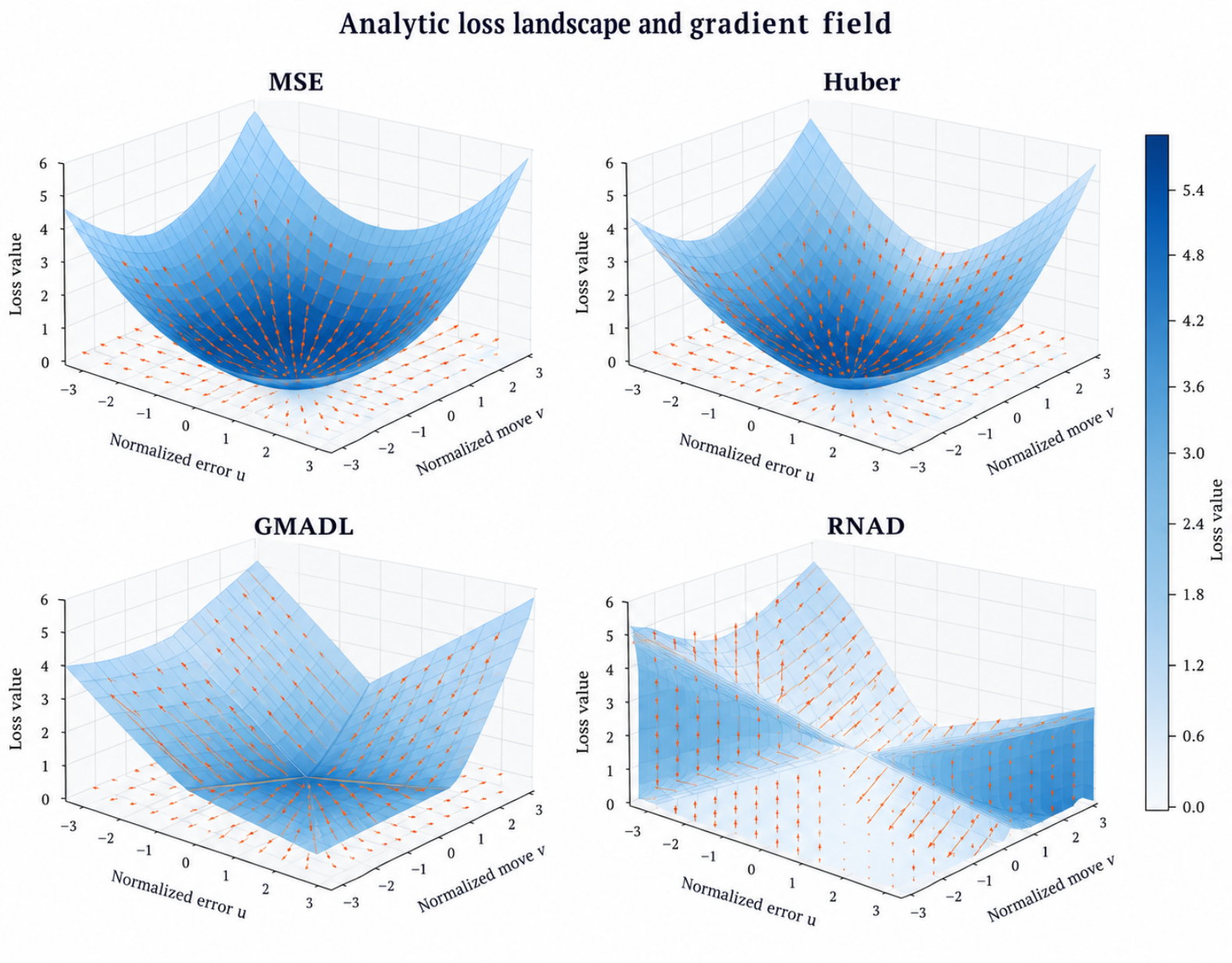}
\caption{\textbf{Gradient-field comparison of MSE, Huber, GMADL, and \RNAD.} MSE gradients grow linearly without bound; Huber uses quadratic small-error and linear tail gradients; GMADL and \RNAD apply smooth nonlinear damping to extreme residuals while preserving informative gradients near small errors.}
\label{fig:gradient-field}
\end{figure}

Figure~\ref{fig:gradient-field} contrasts the gradient vector fields
of MSE, Huber, GMADL, and \RNAD as functions of normalized error \(u_t\)
and realized return \(z_t\). MSE produces gradients that grow linearly
with error magnitude and therefore systematically over-weight tail
observations in parameter updates. Huber retains MSE-like quadratic
behavior near the origin but transitions to linear tails, bounding
gradient norms for large residuals. GMADL and \RNAD introduce smooth
nonlinear damping in the tails: GMADL provides a robust, smoothly
saturated gradient response, while \RNAD maintains steep, informative
gradients near the origin---facilitating precise level learning---and
transitions to sub-linear damping during extreme events. Across the
four losses, the comparison separates unbounded quadratic sensitivity
(MSE), piecewise linear tail control (Huber), and smooth nonlinear tail
damping (GMADL and \RNAD).

\FloatBarrier

\subsection{Regime-Stratified Performance}

\begin{figure}[!htbp]
\centering
\includegraphics[width=0.95\textwidth]{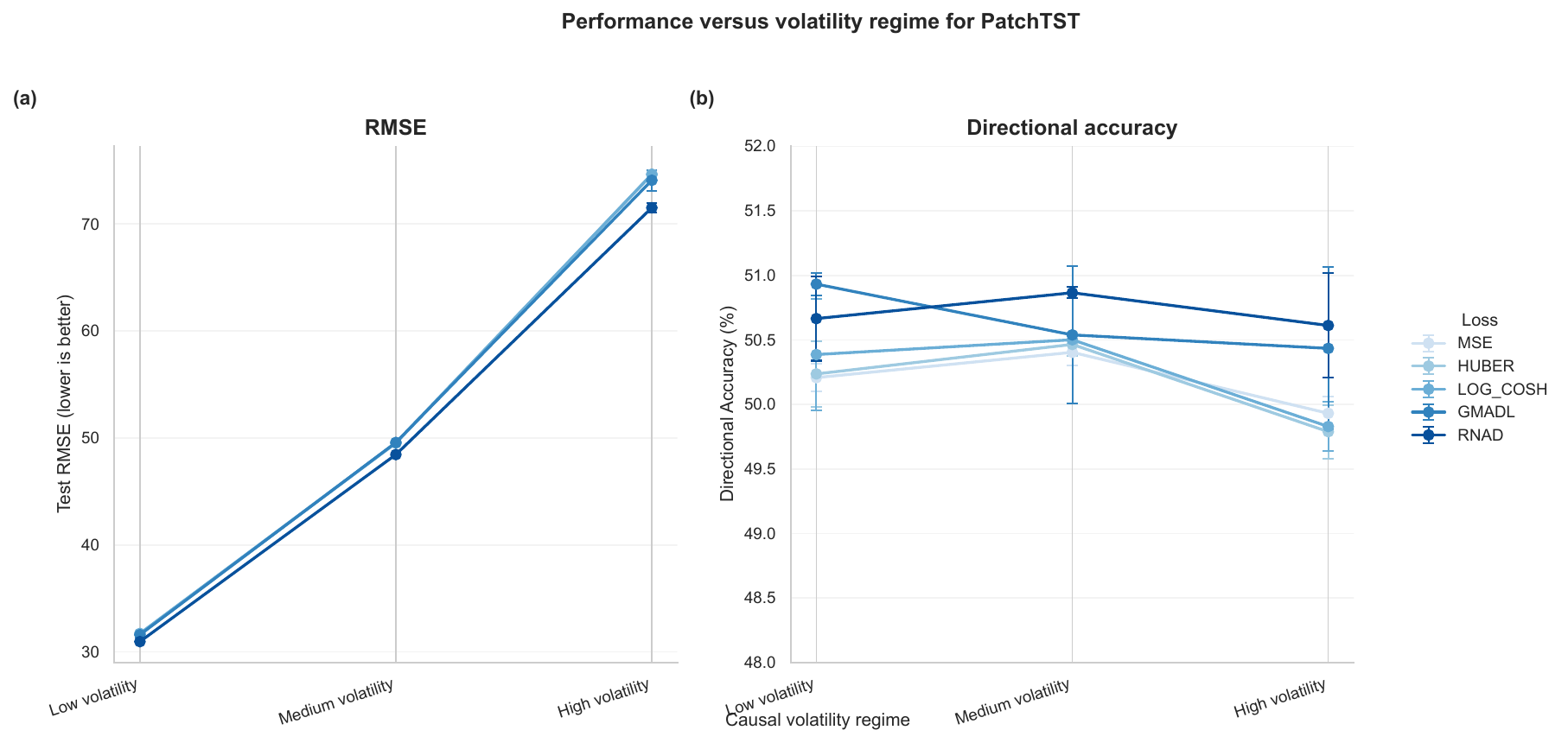}
\caption{\textbf{Performance across volatility regimes.} RMSE and DA are shown for BTCUSD, US500, and XAUUSD under low-, medium-, and high-volatility terciles. RNAD retains its advantage over MSE across regimes, indicating that the gain is not confined to a single volatility band.}
\label{fig:volatility-regimes}
\end{figure}

Figure~\ref{fig:volatility-regimes} stratifies test performance by
causal volatility regime (terciles of realized volatility computed
from training-set statistics, to avoid look-ahead bias). \RNAD
maintains a consistent performance advantage over MSE across all three
regimes, indicating that adaptive normalization generalizes across
volatility levels rather than simply exploiting tail events.

\FloatBarrier

\subsection{Seed Stability}

\begin{figure}[!htbp]
\centering
\includegraphics[width=0.95\textwidth]{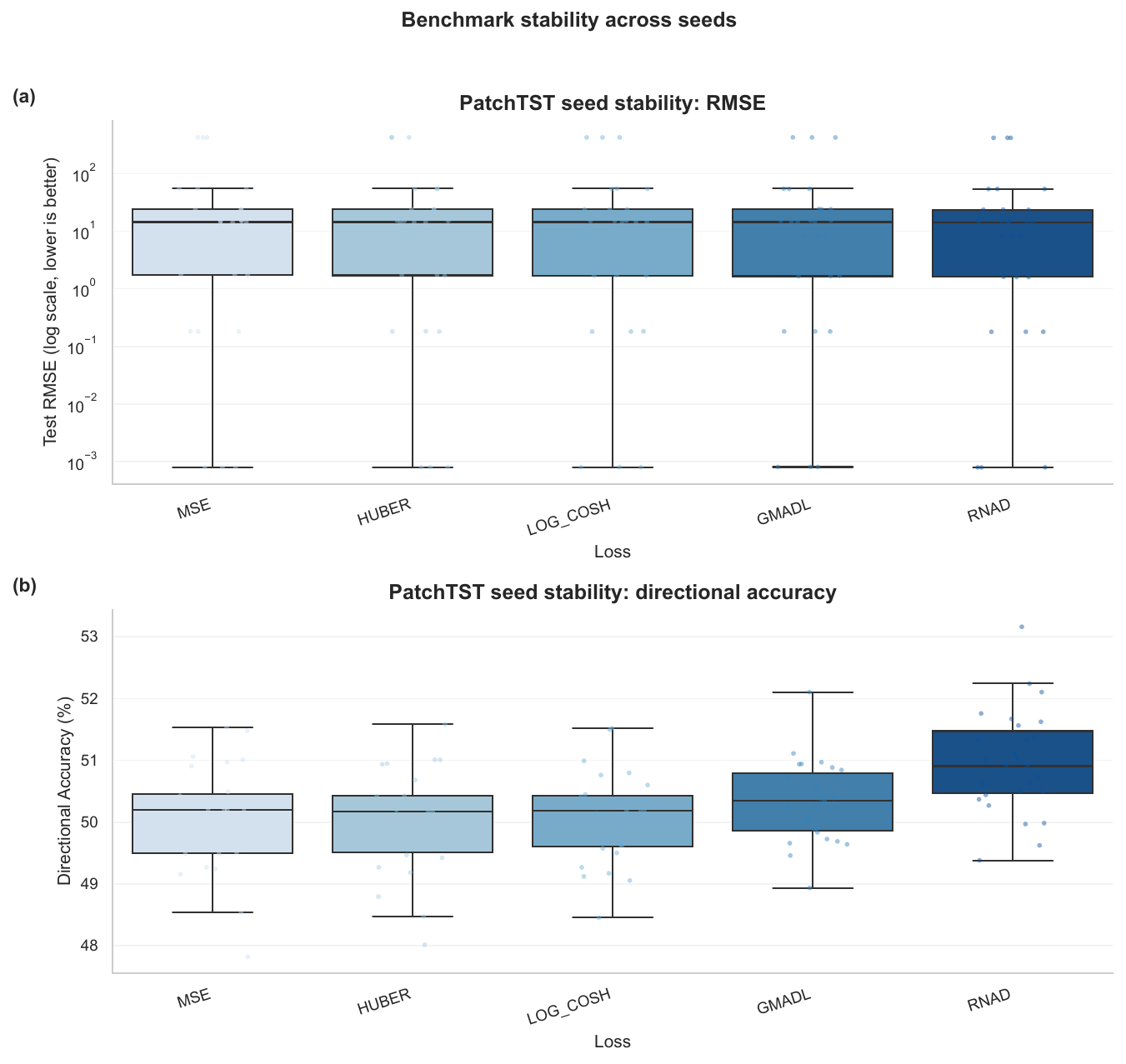}
\caption{\textbf{Seed stability across nine assets.} The boxplots summarize PatchTST test RMSE on a log scale and directional accuracy over three random seeds for each loss, showing that RNAD shifts performance toward lower error and higher sign consistency.}
\label{fig:seed-stability}
\end{figure}

Figure~\ref{fig:seed-stability} shows box-and-whisker distributions
of RMSE and DA across nine assets and three seeds. \RNAD distributions
are consistently shifted toward lower error, with narrow whiskers
indicating that improvements arise from the loss geometry rather than
favorable initialization.

\FloatBarrier

\subsection{Full Ablation: All Assets and Components}

\begin{figure}[!htbp]
\centering
\includegraphics[width=0.95\textwidth]{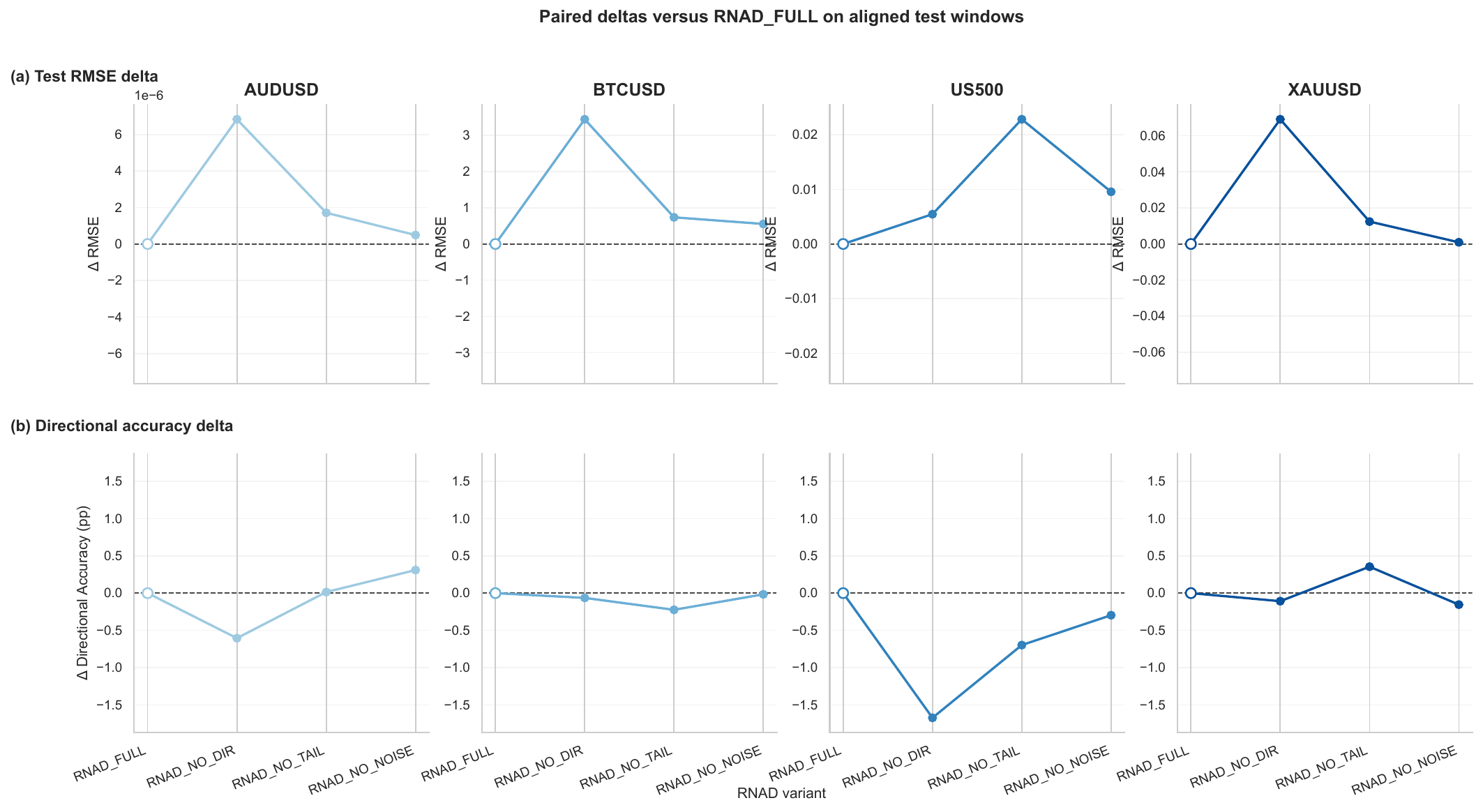}
\caption{\textbf{Per-asset RMSE change under ablation.} The plot shows the change in RMSE relative to the full RNAD loss for each ablation variant on the reported assets, indicating that removing any component is consistently non-beneficial.}
\label{fig:variant-delta}
\end{figure}

\begin{figure}[!htbp]
\centering
\includegraphics[width=0.95\textwidth]{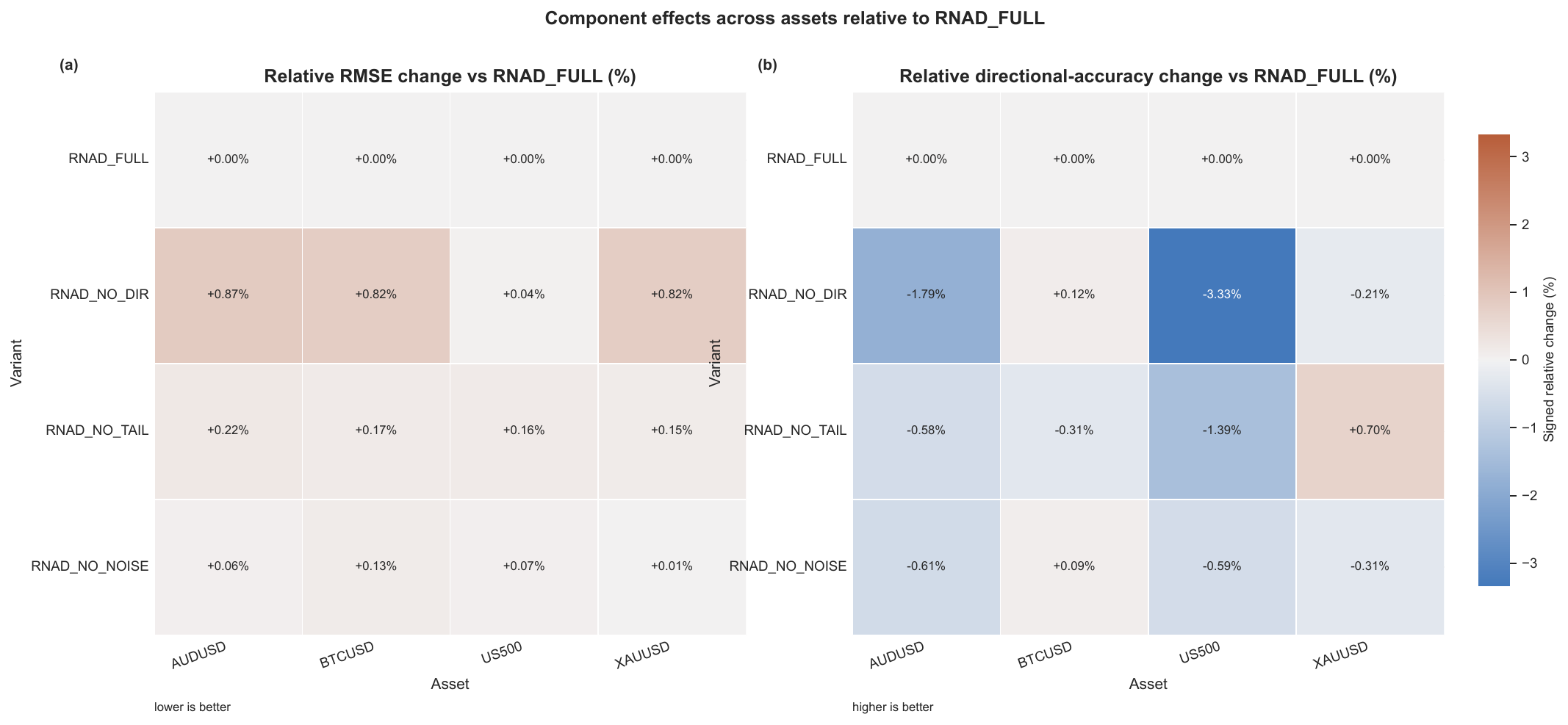}
\caption{\textbf{Component contribution heatmap.} Mean RMSE increases from ablating each RNAD component are shown by asset and component, with darker cells indicating greater reliance on that component. The directional term is the most consistent contributor, while tail gating matters most for the most volatile assets.}
\label{fig:component-effects}
\end{figure}

Figures~\ref{fig:variant-delta} and~\ref{fig:component-effects} extend
the four-asset ablation reported in Section~\ref{sec:ablation}.

\FloatBarrier

\FloatBarrier

\subsection{Computational Overhead}

\RNAD introduces negligible runtime cost relative to MSE. The EMA
update (Eq.~\ref{eq:ema-scale}) requires a single scalar
multiply-add per gradient step. Additional loss computations---tanh,
logistic gate, softplus---are elementwise operations parallelized by
the autograd engine with no synchronization barrier. Memory overhead
amounts to one floating-point scalar per asset. In wall-clock
benchmarks on all four backbones, training and inference throughput
are indistinguishable from MSE at standard batch sizes.

\begin{table}[htbp]
\centering
\caption{Per‑epoch training time and peak GPU memory for RNAD compared with MSE, measured on BTCUSD (seed~178, batch size~64) under the exact benchmark configuration. The total wall‑clock time for the full 50‑epoch training budget is approximated by multiplying the epoch time by 50 (validation overhead is negligible).}
\label{tab:overhead}
\small
\begin{tabular}{lcccc}
\toprule
Backbone & Loss & Time per epoch (s) & Peak GPU memory (MiB) & Est.\ total time (h) \\
\midrule
\multirow{2}{*}{PatchTST} 
  & MSE   & 12.17 & 63.3 & 0.169 \\
  & RNAD  & 13.38 & 63.3 & 0.186 \\
\midrule
\multirow{2}{*}{iTransformer}
  & MSE   & 11.47 & 50.4 & 0.159 \\
  & RNAD  & 12.16 & 50.4 & 0.169 \\
\midrule
\multirow{2}{*}{N-HiTS}
  & MSE   & 8.20  & 26.7 & 0.114 \\
  & RNAD  & 9.03  & 26.7 & 0.125 \\
\midrule
\multirow{2}{*}{TimeXer}
  & MSE   & 12.93 & 34.4 & 0.180 \\
  & RNAD  & 13.91 & 34.4 & 0.193 \\
\bottomrule
\end{tabular}
\par\smallskip\footnotesize
Note: The RNAD overhead consists of a few element‑wise operations (EMA update, tanh, sigmoids, softplus) fully parallelised on the GPU, resulting in a negligible increase in runtime and no measurable increase in peak memory.
\end{table}

\section*{Conflict of Interest}
The author declares that there are no conflicts of interest, financial or otherwise, that could have influenced the research, authorship, or publication of this work.

\section*{Data and Code Availability}

The implementation code and configuration files required to reproduce the experiments in this manuscript are publicly available at the following GitHub repository:

\url{https://github.com/NabeelAhmadSaidd/RNAD}

Processed data artifacts are not publicly available because of proprietary or ethical restrictions. They are available from the corresponding author on reasonable request and subject to a signed data use agreement.
% -----------------------------------------------------------------------
\end{document}